\RequirePackage{fix-cm}
\documentclass[10pt,a4paper]{article}
\usepackage[hmargin=14.5mm,top=18mm,bottom=19mm]{geometry}
\usepackage{amsmath,amssymb}
\usepackage{booktabs}
\usepackage{array}
\usepackage[table]{xcolor}
\usepackage[font=small,labelfont=bf,labelsep=period,singlelinecheck=false]{caption}
\usepackage{graphicx}
\usepackage[nospread]{cuted}
\usepackage{microtype}
\IfFileExists{flushend.sty}{\usepackage{flushend}}{}

\definecolor{seisacttableink}{HTML}{174F4A}
\definecolor{seisacttabletint}{HTML}{EDF5F3}
\definecolor{seisacttablecount}{HTML}{DDEDE8}

\usepackage[super,sort&compress]{natbib}

\PassOptionsToPackage{hyphens}{url}
\usepackage[hidelinks,pdftitle={Unifying seismic measurements reveals computational plasticity in a large language model}]{hyperref}

\hypersetup{pdfauthor={Zicheng Gai, Jiahao Zhao, Jingyi Wang, Jiale Tang, Nan Xu, Daniel Dajun Zeng}}
\title{Unifying seismic measurements reveals\\computational plasticity in a large language model}
\author{Zicheng Gai\textsuperscript{1,2,4}\quad
Jiahao Zhao\textsuperscript{1,3,4,*}\quad
Jingyi Wang\textsuperscript{1}\quad
Jiale Tang\textsuperscript{1}\quad
Nan Xu\textsuperscript{1,3,4,*}\quad
Daniel Dajun Zeng\textsuperscript{3,4,*}}
\date{}

\makeatletter
\renewcommand{\@maketitle}{%
  \begingroup\centering
  {\fontsize{18.3}{21}\selectfont\sffamily\bfseries\@title\par}\vspace{6pt}
  {\large\vphantom{Jiahao Zhao\textsuperscript{1,3,4,*}}\resizebox{.98\linewidth}{!}{\@author}\par}\vspace{3pt}
  {\footnotesize
   \textsuperscript{1}ScienceOne AI, Beijing, China\\
   \textsuperscript{2}Institute of Geology and Geophysics, Chinese Academy of Sciences, Beijing, China\\
   \textsuperscript{3}Institute of Automation, Chinese Academy of Sciences, Beijing, China\\
   \textsuperscript{4}University of Chinese Academy of Sciences, Beijing, China\par}\vspace{2pt}
  {\small\textsuperscript{*}Correspondence to Jiahao Zhao (\href{mailto:zhaojiahao2019@ia.ac.cn}{zhaojiahao2019@ia.ac.cn})\par}
  \endgroup}
\makeatother

\makeatletter
\renewcommand{\section}{\@startsection{section}{1}{\z@}%
  {-12pt plus -2pt minus -1pt}{6pt}{\normalfont\Large\sffamily\bfseries}}
\renewcommand{\subsection}{\@startsection{subsection}{2}{\z@}%
  {-10pt plus -2pt minus -1pt}{5pt}{\normalfont\large\sffamily\bfseries}}
\makeatother
\renewenvironment{abstract}{%
  \par\vspace{10pt}{\color{black!55}\hrule height .45pt}\vspace{8pt}
  \noindent{\large\sffamily\bfseries\abstractname}\par\vspace{3pt}
  \fontsize{9.2}{11}\selectfont\noindent\ignorespaces}{\par}
\begin{document}
\twocolumn[{%
\begin{@twocolumnfalse}
\vspace{-21pt}
\maketitle

\setlength{\leftmargini}{1em}
\pdfbookmark[1]{Abstract}{abstract}
\begin{abstract}
A central goal of scientific machine learning is to translate complex observations into quantitative descriptions of the physical world.
Here we pursue this goal in seismology with SeisAct, a single model that unifies diverse seismic measurements.
SeisAct combines high-resolution waveform features with contextual representations learned by a pretrained large language model.
Across seven core measurements on five datasets, SeisAct achieves state-of-the-art performance overall, ranking first or second on 14 of 17 metrics and on 15 with token-guided correction.
Its frozen representations further enable generalization beyond the original supervision.
Surprisingly, increasing backbone size from 0.6 to 4 billion parameters yields no consistent improvement in measurement accuracy.
This finding motivates mechanistic experiments that reveal pronounced computational plasticity, whereby models sustain similar accuracy despite substantial changes in component importance with initialization, network topology and training history.
SeisAct responds rapidly to natural-language requests, enabling the integration of learned scientific perception with general-purpose reasoning.
Together, these findings suggest a division of labor in scientific machine learning between Science System~1 models that make verifiable measurements directly from observations and Science System~2 models that select and interpret them.
\end{abstract}
\end{@twocolumnfalse}
\vspace{7pt}
}]

\section*{Introduction}
\addcontentsline{toc}{section}{Introduction}
\begingroup\linespread{0.94}\selectfont

Extracting diverse physical measurements from seismic waveforms is fundamental to earthquake monitoring.
To detect earthquakes and estimate their properties, seismologists must interpret noisy signals shaped by the source, propagation path and local site conditions\cite{perol2018perol,mousavi2019cred,mousavi2020eqtransformer,mousavi2020magnet,mousavi2023review}.
Seismologists use arrival times from multiple stations to locate earthquakes\cite{ross2019phaselink,tan2021catalog,chiaraluce2022suites} and combine first-motion polarities with amplitude ratios to constrain focal mechanisms\cite{cheng2023focal}.
A major trend in modern seismology is to automate these analyses\cite{chai2026quakemind,liu2026trace} at scale while maintaining both speed and accuracy.

Deep learning has become a key technology for large-scale, near-real-time earthquake monitoring\cite{tepp2025operational,chen2024texnet}.
As monitoring networks automate an increasing range of measurements\cite{yeck2021neic}, maintaining a separate model for each task becomes increasingly burdensome.
The physical relationships among these measurements provide a compelling basis for their unification.
The P-wave onset, for example, reveals both the arrival time and the direction of first motion\cite{pugh2016bayes,ross2018pwave,zhao2023ditingmotion}.
The interval from this onset to the S-wave arrival constrains the distance to the earthquake\cite{mousavi2020location,li2024seist}.
Neural networks can already estimate several earthquake properties from a single station\cite{lomax2019lomax,lara2023early}.
Some combine arrival picking with polarity classification\cite{zhang2023joint,cai2026seismicxm} or with distance and magnitude estimation\cite{huang2026mseptformer}.
Together, these advances and the underlying physical connections motivate a unified model capable of extracting diverse physical measurements from a single seismogram.

Yet unifying diverse seismic measurements in a single model remains a central challenge.
We identify seven core tasks in single-station seismic monitoring (Table~\ref{tab:single-station-methods}), encompassing earthquake detection, phase identification, arrival picking, first-motion polarity classification and the estimation of back azimuth, epicentral distance and local magnitude.
Existing models achieve broad task coverage largely through task-specific training.
Even models sharing an architecture\cite{li2024seist} or a pretrained encoder\cite{liu2024seislm,saad2026utrans,wang2026seismollm} often require separate weights for individual tasks.
SeisT, for example, covers six of these seven tasks, yet a single set of weights supports at most two\cite{li2024seist}.
OpenTSLM-Seismic accepts natural-language requests for multiple measurements but requires separate training for arrival picking\cite{blanco2026chattingearth}.

This challenge stems in part from the fundamentally different timescales of seismic measurements.
Specialized pickers can precisely resolve wave onsets against background noise\cite{ross2018gpd,zhu2019phasenet,soto2021dpp,chai2025pickerxl} across a wide range of earthquake magnitudes\cite{chai2020transfer,shi2024scale}.
Estimating local magnitude, by contrast, requires capturing peak ground motion\cite{richter1935richter}, which may occur well after the first arrival\cite{dybing2024rapid}.
Compressing long waveforms into coarse temporal intervals can obscure individual onsets, whereas short windows around arrivals can miss the amplitude peaks.
Unifying these measurements therefore requires a shared representation that preserves fine temporal detail while integrating information across the entire waveform.

Here we introduce SeisAct, a single model that unifies seven seismic measurements across timescales.
At the core of SeisAct is a pretrained large language model (LLM) that we adapt through joint supervision on all seven measurement tasks.
SeisAct represents each waveform at two complementary temporal resolutions.
A convolutional network extracts fine-scale waveform features and groups them into tokens, allowing the language model to integrate information across the entire record.
A direct connection preserves the original high-resolution features for fusion with the contextual representations learned by the language model.
This architecture enables a single model to support both local measurements, such as precise arrival picking, and global measurements, such as earthquake magnitude estimation.

\begingroup\setlength{\spaceskip}{0pt}\relax
\rightskip=0pt plus .05em
We establish the feasibility of unified seismic measurement through a comprehensive benchmark spanning five datasets (STEAD\cite{mousavi2019stead}, INSTANCE\cite{michelini2021instance}, PNW-ML\cite{ni2023pnw}, CEED--NCEDC\cite{zhu2025ceed,ncedc2014archive} and MLAAPDE\cite{cole2023mlaapde}), with common test records\cite{munchmeyer2022whichpicker,woollam2022seisbench,yu2023bench} and physically balanced evaluation protocols.
SeisAct achieves state-of-the-art performance overall, ranking first or second on 14 of 17 metrics against specialized models.
Our token-guided correction method further raises this number to 15 (Table~\ref{tab:unified-seven-task-benchmark}).
The learned representations also support measurements beyond the original supervision, including source depth and hypocentral distance.\par\endgroup

Given the diversity of the seven tasks, we expected larger models to perform better.
Surprisingly, \mbox{increasing} the size of the pretrained language model from 0.6 to 4 billion parameters yields no consistent improvement in measurement accuracy.
Even a substantial reduction in network depth preserves the accuracy of several measurements after adaptation.
These findings challenge the assumption that greater model capacity necessarily translates into better scientific measurement.
What computational mechanisms underlie this unexpected stability in measurement accuracy?

We reveal how LLMs can sustain measurement accuracy by reorganizing their internal computations.
We term this capacity \emph{computational plasticity}.
Mechanistic experiments in SeisAct reveal that the importance of a network component is not an intrinsic property of its weights.
Model initialization, network topology and training history can profoundly reshape the roles of individual components while leaving measurement accuracy largely unchanged.
Our findings extend previous work on the diversity of computational solutions to the same task\cite{zhong2023clock,huang2025degeneracy} and challenge a common assumption underlying importance-based model pruning\cite{liu2019pruning,fang2025tinyfusion,salim2026recovery} and neural architecture search\cite{wang2021selection,yu2020search,xu2022interference}---that component importance persists after architectural modification and adaptation.

SeisAct reveals a complementary role for LLMs in science.
In agentic workflows, frontier language models can analyze scientific observations through reasoning, code generation and tool use.
Yet some physical measurements remain challenging even with these capabilities.
SeisAct learns to extract physical measurements directly from waveforms and uses natural-language instructions to select which measurements to make.
Access to SeisAct substantially improves the ability of general-purpose language models to identify seismic wave arrivals.
This suggests a division of labor in scientific machine learning, consistent with dual-process theory\cite{evans2013dualprocess} and its applications in AI\cite{almeida2026systemone,zhang2026clinicalsystemone}:
\emph{Science System~1} models learn to make rapid, verifiable measurements directly from observations, whereas \emph{Science System~2} models engage in deliberative reasoning to select and interpret these measurements.

We first evaluate SeisAct's ability to unify seismic measurements across timescales and extend beyond its original supervision (Fig.~\ref{fig:unified-measurements}).
We then investigate the limits of model scaling across seismic tasks (Fig.~\ref{fig:backbone-scaling}).
Next, we explore how computational plasticity enables models to sustain similar accuracy through different internal computations (Fig.~\ref{fig:encoder-topology}).
Finally, we compare Science System~1 and System~2 approaches to seismic measurement and examine how learned scientific perception can complement general-purpose reasoning (Fig.~\ref{fig:system-one}).
\par\endgroup

\setlength{\stripsep}{13pt plus 1pt minus 1pt}
\begin{strip}
\noindent\begin{minipage}{\linewidth}
\captionsetup{type=table,skip=6pt}
\caption{Task coverage and prediction interfaces of single-station waveform models}
\label{tab:single-station-methods}
\begingroup
\fontsize{9}{10}\selectfont
\setlength{\tabcolsep}{1.7pt}
\renewcommand{\arraystretch}{1.02}
\newcommand{\reported}{\checkmark}
\newcommand{\seisactmark}{\textcolor{seisacttableink}{\reported}}
\newcommand{\derived}{\ensuremath{\diamond}}
\newcommand{\modelname}[1]{%
  \renewcommand{\arraystretch}{0.86}%
  \raisebox{0pt}[11pt][6pt]{\begin{tabular}{@{}c@{}}#1\end{tabular}}}
\newcommand{\modelheading}[2]{\shortstack{\modelname{#1}\\{\scriptsize\strut[\spaceskip=1sp\kern-1pt\citenum{#2}]}}}
\begin{tabular*}{\linewidth}{
  @{\extracolsep{\fill}}l
  *{9}{c}
  >{\columncolor{seisacttabletint}[\tabcolsep][0pt]\centering\arraybackslash}p{.083\linewidth}@{}
}
\toprule
\shortstack[l]{\modelname{\textbf{Task or design}}\\{\scriptsize\strut}} &
  \modelheading{\textbf{PhaseNet}}{zhu2019phasenet} &
  \modelheading{\textbf{EQT}}{mousavi2020eqtransformer} &
  \modelheading{\textbf{SeisLM}}{liu2024seislm} &
  \modelheading{\textbf{SeisT}}{li2024seist} &
  \modelheading{\textbf{Seismic}\\\textbf{XM}}{cai2026seismicxm} &
  \modelheading{\textbf{MSEP-}\\\textbf{TFormer}}{huang2026mseptformer} &
  \modelheading{\textbf{U-Trans}}{saad2026utrans} &
  \modelheading{\textbf{SeisMo}\\\textbf{LLM}}{wang2026seismollm} &
  \modelheading{\textbf{OpenTSLM-}\\\textbf{Seismic}}{blanco2026chattingearth} &
  \shortstack{\modelname{\textcolor{seisacttableink}{\textbf{SeisAct}}}\\{\scriptsize\strut}} \\
\midrule
\textbf{Task coverage} & & & & & & & & & & \\
\quad Event detection &
  \derived & \reported & \derived & \reported & \derived & \reported & & \derived & \reported & \seisactmark \\
\quad P/S phase ID &
  \derived & \derived & \derived & \derived & \derived & & & \derived & & \seisactmark \\
\quad P/S arrival picking &
  \reported & \reported & \reported & \reported & \reported & \reported & \reported & \reported & \reported & \seisactmark \\
\quad P-wave polarity &
  & & & \reported & \reported & & \reported & \reported & & \seisactmark \\
\quad Back azimuth &
  & & & \reported & & & & \reported & & \seisactmark \\
\quad Epicentral distance &
  & & & \reported & & \reported & & \reported & \reported & \seisactmark \\
\quad Magnitude &
  & & & \reported & & \reported & \reported & \reported & \reported & \seisactmark \\
\midrule
\textbf{Weight sharing} & & & & & & & & & & \\
\quad Across checkpoints &
  1/7 & 2/7 & 1/7 & 6/7 & 2/7 & 4/7 & 3/7 & 5/7 & 4/7 & 7/7 \\
\quad One checkpoint &
  1/7 & 2/7 & 1/7 & 2/7 & 2/7 & 3/7 & 1/7 & 1/7 & NR &
  \cellcolor{seisacttablecount}\textcolor{seisacttableink}{\textbf{7/7}} \\
\midrule
\textbf{Task selection} & & & & & & & & & & \\
\quad Fixed outputs or ID &
  \reported & \reported & \reported & & \reported & \reported & & & & \seisactmark \\
\quad Task-specific weights &
  & & & \reported & & & \reported & \reported & & \\
\quad Language prompt &
  & & & & & & & & \reported & \seisactmark \\
\midrule
\textbf{Output form} & & & & & & & & & & \\
\quad Structured outputs &
  \reported & \reported & \reported & \reported & \reported & \reported & \reported & \reported & & \seisactmark \\
\quad Text and regression &
  & & & & & & & & \reported & \\
\bottomrule
\end{tabular*}
\par\endgroup
\smallskip
{\footnotesize
The comparison covers single-station measurements. EQT denotes EQTransformer. Checks mark
directly supported tasks or documented design choices. Diamonds (\(\diamond\)) mark detection or phase identification
derived from P/S picking or noise probabilities\cite{munchmeyer2022whichpicker,liu2024seislm}
(see also Table~\ref{tab:unified-seven-task-benchmark}).
Blank cells denote unlisted capabilities. Task counts exclude derived scores. Table~\ref{tab:unified-seven-task-benchmark} uses task identifiers for SeisAct. We test language requests separately. P and S picking
count as one task, polarity refers to P first motion, and magnitude follows each study's scale.
SeisAct supports \(M_\mathrm{L}\), \(M_\mathrm{D}\) and \(M_\mathrm{w}\). The benchmark evaluates only \(M_\mathrm{L}\).
MSEP-TFormer uses a separately trained event detector. U-Trans predicts location coordinates
and depth as a separate task. OpenTSLM-Seismic reports picking separately and gives no
single-checkpoint count (NR).
\par\smallskip
Other single-station examples include PhaseNeXt\cite{naoi2026phasenext}, PickerXL\cite{chai2025pickerxl},
EQCCT\cite{saad2023eqcct}, SkyNet\cite{aguilarsuarez2025skynet} and EQTP\cite{peng2025eqtp}
for arrival picking, DiTingMotion\cite{zhao2023ditingmotion} and EQTP for polarity,
and MagNet\cite{mousavi2020magnet} for magnitude.\par}
\end{minipage}
\end{strip}
\clubpenalty=6000
\brokenpenalty=4000

\section*{Results}
\addcontentsline{toc}{section}{Results}

\subsection*{Unified seismic measurement\\across timescales}
\addcontentsline{toc}{subsection}{Unified seismic measurement across timescales}

\begin{figure*}[!t]
\centering
\captionsetup{skip=5pt,font=footnotesize}
\includegraphics[width=\linewidth]{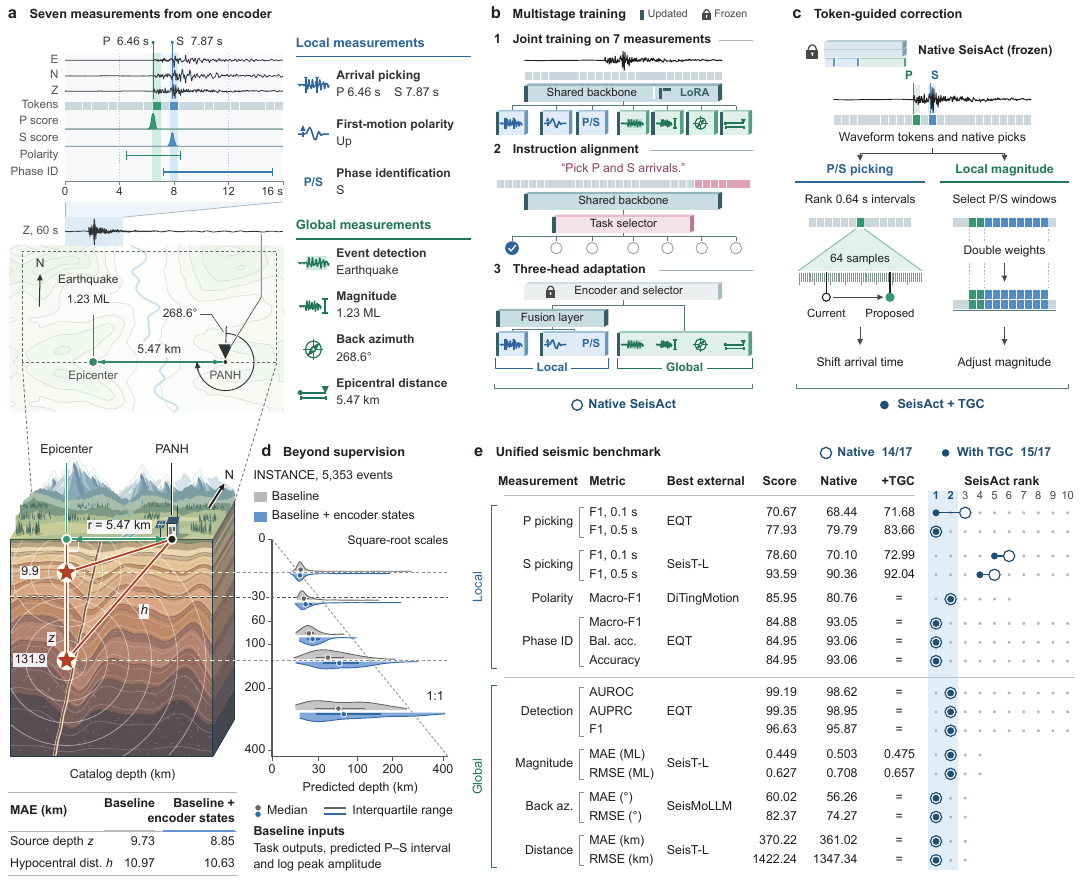}
\caption{\textbf{Unified seismic measurement and transfer to source depth and hypocentral distance.}
\textbf{a}, Three local and four global measurements from a 60\,s record at station PANH sampled at 100\,Hz. The first 16\,s show east, north and vertical motion (E, N, Z). Green and blue bands mark tokens containing the predicted P and S arrivals, respectively. Brackets indicate the polarity window centered on the reference P arrival and the phase identification window. The schematic map shows the predicted epicenter.
\textbf{b}, Dark bars mark modules updated during each stage. Joint training on seven measurements adapts the shared backbone via LoRA and RMSNorm. The tick marks the selected task in the instruction alignment example. During final adaptation, the encoder and selector remain frozen (lock) while the fusion layer and three heads are trained.
\textbf{c}, Token-guided correction (TGC) ranks 0.64\,s intervals and accepts or rejects a proposed shift within the selected interval. For local magnitude, TGC doubles the weight of tokens near the original picks.
\textbf{d}, Beneath the area outlined in \textbf{a}, two hypothetical sources share epicentral distance \(r\) but differ in depth \(z\) and hypocentral distance \(h\). To test whether frozen encoder states add information about source geometry, we fitted readouts with and without these states. Both used task outputs, the predicted P--S interval and log peak amplitude. Each row compares the two distributions of predicted depth for one catalog depth group (boundaries at 30, 60, 100 and 200\,km). Rows lie at the group medians of catalog depth and together cover 5,353 INSTANCE events at 196 held-out stations. Dots and bars show medians and interquartile ranges of predictions pooled over three fits. Both axes use square-root scales. The diagonal marks equality.
\textbf{e}, Benchmark scores (\%), errors and ranks (Table~\ref{tab:unified-seven-task-benchmark}). Open circles (native) and filled dots (with TGC) show ranks against the same external models for each metric. Concentric symbols indicate equal ranks. Gray dots mark other available ranks. Shading highlights the top two. Equals signs denote unchanged predictions. EQT, EQTransformer. MAE, mean absolute error. RMSE, root mean square error.}
\label{fig:unified-measurements}
\end{figure*}

One SeisAct model made all seven measurements with the same set of weights, resolving individual wave arrivals and estimating earthquake properties from the full seismogram (Fig.~\ref{fig:unified-measurements}a).
At station PANH, for example, it picked both arrivals and placed the epicenter almost due west of the station.
Joint training on seven measurements brought detection, phase identification, arrival picking at 0.1\,s and polarity close to their final F1 scores. Subsequent instruction alignment and adaptation of the prediction heads changed these scores little (Fig.~\ref{fig:unified-measurements}b and Supplementary Table~9).

\begin{table*}[t]
\captionsetup{skip=5pt,font=small}
\centering
\caption{Performance of SeisAct and specialized models on a unified seven-task seismic benchmark}
\label{tab:unified-seven-task-benchmark}
\begingroup
\fontsize{7.3}{9.65}\selectfont
\setlength{\tabcolsep}{0.6pt}
\newcommand{\derivedscore}{\rlap{\textsuperscript{\(\diamond\)}}}
\renewcommand{\arraystretch}{1.11}
\begin{tabular*}{\linewidth}{@{\extracolsep{\fill}}l>{\columncolor{seisacttablecount}}r*{9}{r<{\hspace{3.4pt}}}rr>{\columncolor{seisacttabletint}[\tabcolsep][0pt]}r@{}}
\toprule
 & \multicolumn{1}{c}{Shared} & \multicolumn{2}{c}{Task-specific} & \multicolumn{9}{c}{Other baselines} & \multicolumn{1}{c@{}}{Corrected} \\
\cmidrule(lr){2-2}\cmidrule(lr){3-4}\cmidrule(lr){5-13}\cmidrule(l){14-14}
Metric & \shortstack[r]{\textbf{SeisAct}\\Native} & \shortstack[r]{SeisMo\\LLM} & SeisT-L & \shortstack[r]{Seismic\\XM} & PhaseNet & EQT & EQTP & \shortstack[r]{Picker\\XL} & EQCCT & SkyNet & \shortstack[r]{DiTing\\Motion} & MagNet & \shortstack[r]{SeisAct\\+ TGC} \\
\midrule
\multicolumn{14}{@{}l}{\textit{Event detection}} \\
AUROC \(\uparrow\) & 0.98616\textsuperscript{2} & 0.95703\derivedscore & 0.98608 & 0.87899\derivedscore & 0.98328\derivedscore & \textbf{0.99186} & 0.86738\derivedscore & 0.97631\derivedscore & 0.98416\derivedscore & 0.38134\derivedscore & --- & --- & \(=\) \\
AUPRC \(\uparrow\) & 0.98950\textsuperscript{2} & 0.96495\derivedscore & 0.98940 & 0.90542\derivedscore & 0.98585\derivedscore & \textbf{0.99347} & 0.90198\derivedscore & 0.97999\derivedscore & 0.98739\derivedscore & 0.48365\derivedscore & --- & --- & \(=\) \\
F1 \(\uparrow\) & 0.95870\textsuperscript{2} & 0.90299\derivedscore & 0.86285 & 0.81531\derivedscore & 0.95842\derivedscore & \textbf{0.96630} & 0.81580\derivedscore & 0.94692\derivedscore & 0.95761\derivedscore & 0.66604\derivedscore & --- & --- & \(=\) \\
\addlinespace[2pt]
\multicolumn{14}{@{}l}{\textit{P/S phase identification}} \\
Macro-F1 \(\uparrow\) & \textbf{0.93054}\textsuperscript{1} & 0.72216\derivedscore & 0.48851\derivedscore & 0.64751\derivedscore & 0.62521\derivedscore & \underline{0.84881}\derivedscore & 0.65886\derivedscore & 0.49861\derivedscore & 0.43242\derivedscore & 0.53243\derivedscore & --- & --- & \(=\) \\
Balanced acc. \(\uparrow\) & \textbf{0.93059}\textsuperscript{1} & 0.73453\derivedscore & 0.49583\derivedscore & 0.64857\derivedscore & 0.63426\derivedscore & \underline{0.84954}\derivedscore & 0.65889\derivedscore & 0.52853\derivedscore & 0.50382\derivedscore & 0.55446\derivedscore & --- & --- & \(=\) \\
Accuracy \(\uparrow\) & \textbf{0.93059}\textsuperscript{1} & 0.73453\derivedscore & 0.49583\derivedscore & 0.64857\derivedscore & 0.63426\derivedscore & \underline{0.84954}\derivedscore & 0.65889\derivedscore & 0.52853\derivedscore & 0.50382\derivedscore & 0.55446\derivedscore & --- & --- & \(=\) \\
\addlinespace[2pt]
\multicolumn{14}{@{}l}{\textit{Arrival picking}} \\
P F1, 0.1\,s \(\uparrow\) & 0.68445\textsuperscript{3} & 0.66470 & 0.67411 & 0.58082 & 0.68476 & \textbf{0.70668} & 0.50311 & 0.65614 & 0.65155 & 0.09162 & --- & --- & \textbf{0.71677}\textsuperscript{1} \\
P F1, 0.5\,s \(\uparrow\) & \textbf{0.79793}\textsuperscript{1} & 0.70952 & 0.74283 & 0.74586 & 0.74216 & \underline{0.77932} & 0.58863 & 0.70408 & 0.73776 & 0.26491 & --- & --- & \textbf{0.83659}\textsuperscript{1} \\
S F1, 0.1\,s \(\uparrow\) & 0.70103\textsuperscript{6} & 0.77310 & \textbf{0.78603} & 0.47715 & 0.75858 & 0.72967 & 0.57616 & 0.73485 & 0.69611 & 0.08868 & --- & --- & 0.72994\textsuperscript{5} \\
S F1, 0.5\,s \(\uparrow\) & 0.90355\textsuperscript{5} & 0.92506 & \textbf{0.93592} & 0.84328 & 0.92030 & 0.92225 & 0.74628 & 0.89112 & 0.86729 & 0.40222 & --- & --- & 0.92043\textsuperscript{4} \\
\addlinespace[2pt]
\multicolumn{14}{@{}l}{\textit{P first-motion polarity}} \\
Macro-F1 \(\uparrow\) & 0.80761\textsuperscript{2} & 0.66458 & 0.33333 & 0.77549 & --- & --- & 0.60424 & --- & --- & --- & \textbf{0.85953} & --- & \(=\) \\
\addlinespace[2pt]
\multicolumn{14}{@{}l}{\textit{Back azimuth (\(^\circ\))}} \\
MAE \(\downarrow\) & \textbf{56.26}\textsuperscript{1} & \underline{60.02} & 62.71 & --- & --- & --- & --- & --- & --- & --- & --- & --- & \(=\) \\
RMSE \(\downarrow\) & \textbf{74.27}\textsuperscript{1} & \underline{82.37} & 83.14 & --- & --- & --- & --- & --- & --- & --- & --- & --- & \(=\) \\
\addlinespace[2pt]
\multicolumn{14}{@{}l}{\textit{Epicentral distance (km)}} \\
MAE \(\downarrow\) & \textbf{361.02}\textsuperscript{1} & 378.72 & \underline{370.22} & --- & --- & --- & --- & --- & --- & --- & --- & --- & \(=\) \\
RMSE \(\downarrow\) & \textbf{1347.34}\textsuperscript{1} & 1435.83 & \underline{1422.24} & --- & --- & --- & --- & --- & --- & --- & --- & --- & \(=\) \\
\addlinespace[2pt]
\multicolumn{14}{@{}l}{\textit{Local magnitude}} \\
MAE \(\downarrow\) & 0.50328\textsuperscript{2} & 0.60324 & \textbf{0.44856} & --- & --- & --- & --- & --- & --- & --- & --- & 1.00084 & 0.47539\textsuperscript{2} \\
RMSE \(\downarrow\) & 0.70842\textsuperscript{2} & 0.84465 & \textbf{0.62730} & --- & --- & --- & --- & --- & --- & --- & --- & 1.46738 & 0.65732\textsuperscript{2} \\
\bottomrule
\end{tabular*}
\par\endgroup
\par\medskip
\begin{minipage}{\linewidth}
\footnotesize
Models shared records, labels and scoring weights within each task. Numeric superscripts give separate SeisAct ranks including derived scores. Bold, first place. Underline, best external score when native SeisAct leads. \(=\), unchanged. Dashes, unavailable.
Diamonds (\(\diamond\)) mark scores derived from P/S picking or noise probabilities. All nine external pickers used derived phase scores and seven (including SeisMoLLM\cite{wang2026seismollm}) used derived detection scores. EQT and SeisT-L\cite{li2024seist} used event channels. Equal class weights yield identical phase accuracies (Supplementary Methods~S2). EQCCT uses separate P and S weights. EQT, EQTransformer. AUROC and AUPRC, areas under the receiver operating characteristic and precision--recall curves. RMSE, root mean square error.
\end{minipage}
\end{table*}

We constructed a unified benchmark from five datasets to compare SeisAct with 11 other model families.
For each task, we evaluated all models on the same records and gave each contributing dataset equal weight.
We balanced physical conditions relevant to each measurement, including signal quality at the P onset for P picking and the interval between arrivals for S picking.

Given the task identifier, a single SeisAct checkpoint ranked first or second on 14 of 17 metrics (Fig.~\ref{fig:unified-measurements}e and Table~\ref{tab:unified-seven-task-benchmark}).
Other models with broad task coverage, including SeisMoLLM and SeisT-L, required multiple checkpoints (Table~\ref{tab:single-station-methods}).
The strengths of the shared model spanned both timescales. It distinguished P from S waves more accurately than any of the baselines and gave the lowest errors in back azimuth and epicentral distance.

Accurate phase identification did not always translate into precise arrival times.
Specialists retained an advantage in first-motion polarity and particularly in S picking.
Most of the gap in S-wave F1 at 0.1\,s relative to SeisT-L came from picks that missed this tolerance but fell within 0.5\,s of the reference arrival (Supplementary Table~3).
The concentration of errors near the onset suggested that more precise timing might be recoverable from the frozen representations.
\newpage

\begin{figure*}[!t]
\centering
\captionsetup{font=footnotesize,skip=5pt}
\includegraphics[width=.945\linewidth]{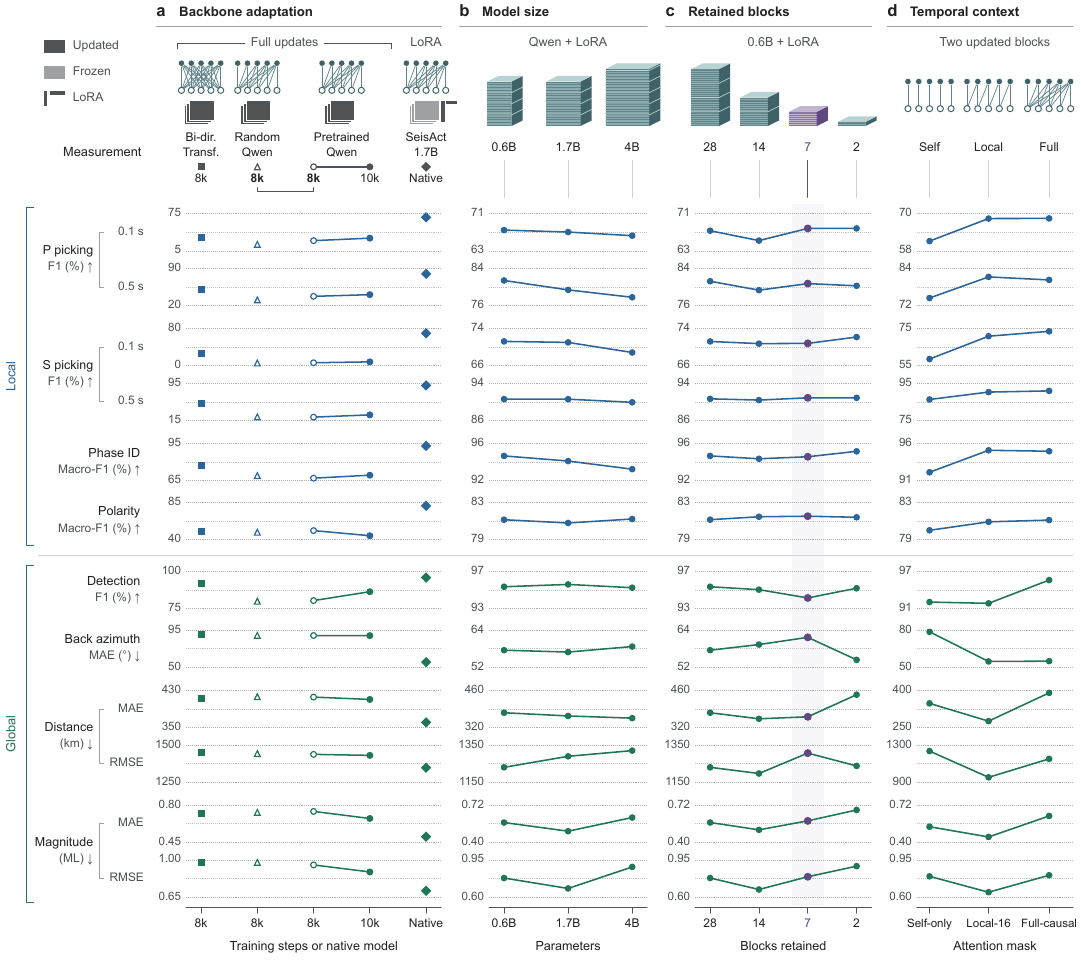}
\caption{\textbf{Seismic measurement across backbone architectures, sizes and attention ranges.}
Local readouts are blue, global readouts green. Points mark checkpoints and arrows indicate improvement. In each column, both F1 scales per phase span the same range in percentage points (pp). MAE, mean absolute error. RMSE, root mean square error.
\textbf{a}, Three controls received 8,000 full updates on identical batches. The bracket links Qwen3-1.7B models differing only in initialization (Supplementary Tables~8 and~9). The line tracks pretrained Qwen to 10,000 updates. Native SeisAct used longer, multistage training with low-rank adaptation (LoRA).
\textbf{b}, Model size with LoRA at 50,000 updates (49,000 for 4B).
\textbf{c}, Qwen3-0.6B at 50,000 updates. Purple marks the seven-block model ending in block~28 (Fig.~\ref{fig:encoder-topology}a,c). Panels \textbf{b,c} share vertical scales by row. Separate runs for 0.6B in \textbf{b} and 28 blocks in \textbf{c} used the same checkpoint, test records and picking thresholds. At 0.1\,s, F1 differences (two minus 28 blocks) were 0.50\,pp for P (paired 95\% interval, $-0.94$ to 1.95) and 0.94\,pp for S ($-0.36$ to 2.24).
\textbf{d}, Two fully updated blocks attend to the current token, the last 16 tokens or all tokens so far. Validation loss was lowest at 50,000 updates for the first two masks and 49,000 for the third. All models in \textbf{a}--\textbf{d} retained the convolutional skip connection (Supplementary Tables~8--13).}
\label{fig:backbone-scaling}
\end{figure*}

\begingroup\linespread{1.075}\selectfont
\setlength{\parskip}{7pt}
The temporal organization of waveform representations offers a way to refine measurements without retraining the backbone.
Token-guided correction (TGC) improved both P and S picking (Fig.~\ref{fig:unified-measurements}c,e).
TGC used waveform tokens and local signal features to select an interval and refine the arrival time within it.
The gains recurred on held-out STEAD and INSTANCE events\cite{mousavi2019stead,michelini2021instance}, although P and S picking F1 at 0.1\,s fell slightly on the Pacific Northwest subset (Supplementary Table~5).
Corrected P picks ranked first at both tolerances.
For S, correction narrowed the gap to SeisT-L (Table~\ref{tab:unified-seven-task-benchmark}).

\looseness=1
The timing of individual arrivals also helped the model estimate local magnitude from the full record (Fig.~\ref{fig:unified-measurements}c).
With the encoder and magnitude head frozen, TGC reduced magnitude errors on the benchmark and on held-out INSTANCE events by giving greater weight to tokens near the original picks.
Reweighting the same number of background tokens had little effect (Supplementary Table~5).
A predicted arrival time can thus serve both as a physical measurement and as a guide to the waveform features most informative for another measurement.
After correction, SeisAct ranked first or second on 15 of 17 metrics. The two exceptions were the S-picking scores (Table~\ref{tab:unified-seven-task-benchmark}).
\newpage
\endgroup

The frozen encoder retained information about source depth and hypocentral distance, two quantities it had never been trained to predict.
SeisAct's estimates of epicentral distance and the interval between arrivals already constrain source geometry.
To test whether the waveform representations added information, we trained readouts for depth and hypocentral distance using SeisAct's outputs, the predicted P--S interval and log peak amplitude, with or without the frozen representations (Fig.~\ref{fig:unified-measurements}d and Supplementary Fig.~2a,b).
At INSTANCE stations held out from readout development, adding the frozen representations reduced mean absolute error for both targets.

Across all five depth ranges, the median prediction moved closer to the catalog median (Fig.~\ref{fig:unified-measurements}d).
Events at depths of 30\,km or more accounted for most of the overall reduction in depth error, although their depths remained underestimated.
For shallower events, depth ordering improved modestly but the change in mean absolute error was uncertain (Supplementary Table~6).

The benefit of adding frozen states varied across regions.
Both estimates improved on STEAD and CEED without refitting the readouts, whereas changes were uncertain in the Pacific Northwest.
On MLAAPDE, depth error fell but hypocentral distance error rose (Supplementary Table~7).

The same encoder thus resolved individual wave onsets and retained information about source geometry beyond its original training targets.
\newpage

\subsection*{The limits of model scaling}
\addcontentsline{toc}{subsection}{The limits of model scaling}

The effect of language pretraining varied by task (Fig.~\ref{fig:backbone-scaling}a).
We compared pretrained and randomly initialized Qwen3-1.7B after 8,000 full-parameter updates on identical batches.
At 0.1\,s, pretraining improved P picking F1 but had little effect on S picking F1. Phase identification macro-F1 fell.
A bidirectional Transformer trained on the same batches achieved higher P and S picking F1 than either Qwen model.
We did not extend its training beyond 8,000 updates because precise P and S arrival localization on the development set showed little further improvement after 6,500 updates.
SeisAct, which adapted the pretrained backbone using LoRA during waveform training, substantially outperformed the fully fine-tuned Qwen model across all seven measurements. We stopped the pretrained Qwen control at 10,000 updates because the extra 2,000 updates narrowed the gap to SeisAct only slightly (Supplementary Table~9).

With LoRA, increasing backbone size from 0.6 to 4 billion parameters yielded no consistent gain in accuracy (Fig.~\ref{fig:backbone-scaling}b).
P and S picking F1 and phase identification macro-F1 declined slightly with model size.
For epicentral distance, MAE fell but RMSE rose.
Magnitude estimates were most accurate at the intermediate size of 1.7 billion parameters (Supplementary Table~10).

The 0.6B model retained much of its accuracy with fewer layers.
Layers that matter at inference\cite{michel2019heads,men2025shortgpt} may become dispensable if the remaining layers can adapt\cite{prasanna2020tickets,sajjad2023dropping,gromov2025deeper}.
We therefore adapted Qwen3-0.6B with 28, 14, seven or two blocks on equal numbers of waveforms (Fig.~\ref{fig:backbone-scaling}c).
\mbox{With just two blocks,} P and S picking F1 at 0.1\,s remained within one percentage point of the full model.
Phase identification and polarity also changed little, but errors in epicentral distance and magnitude increased (Supplementary Tables~11~and~12).

\begingroup\linespread{0.95}\selectfont
In two-block models, extending attention from one to 16 tokens improved both P and S picking (Fig.~\ref{fig:backbone-scaling}d).
Access to earlier tokens further improved S picking but had little effect on P picking (Supplementary Fig.~3c).

A fusion layer combines the Transformer output with local features from a convolutional skip connection, which supplies eight frames per token.
In a separate 1.7B ablation, removing the skip connection reduced P and S picking F1 more at 0.1 than at 0.5\,s, even when we retrained the fusion layer.
Given the reference P arrival, polarity macro-F1 barely changed (Supplementary Table~13).

We ran the 28- and seven-block 0.6B models on each waveform before and after perturbing the onset. We then replaced features from the original run with those from the perturbed run, one pathway at a time.
At both depths, P and S hit rates at 0.1\,s fell much more after replacing the skip features than after replacing the Transformer output (Supplementary Table~20).
This direct path helps preserve fine timing at reduced depth.

Polarity relied mainly on the Transformer, yet its accuracy also changed little with depth.
Could stable accuracy conceal a change in the roles of individual layers\cite{tigges2024circuits,pandere2026rewired}?

\subsection*{The emergence of computational plasticity}
\addcontentsline{toc}{subsection}{The emergence of computational plasticity}

Models could differ in their reliance on individual layers even at the same depth.
The pretrained and randomly initialized Qwen3-1.7B models achieved nearly identical event detection F1 scores but differed in their reliance on the final four attention layers (Fig.~\ref{fig:encoder-topology}b).
To measure this reliance, we exchanged attention outputs between runs on the original and perturbed versions of each waveform and recorded the change in correct-class probability (illustrated for polarity in Fig.~\ref{fig:encoder-topology}a).
On earthquake records, this change was larger in the pretrained model, whether we scrambled Fourier phases, shuffled 5\,s segments or reversed the waveform in time.
We found no clear difference on noise records (Supplementary Fig.~6b and Supplementary Table~15).

\begin{figure*}[p]
\vspace*{-9pt}
\centering
\captionsetup{font=footnotesize,skip=4pt}
\includegraphics[width=.949\linewidth]{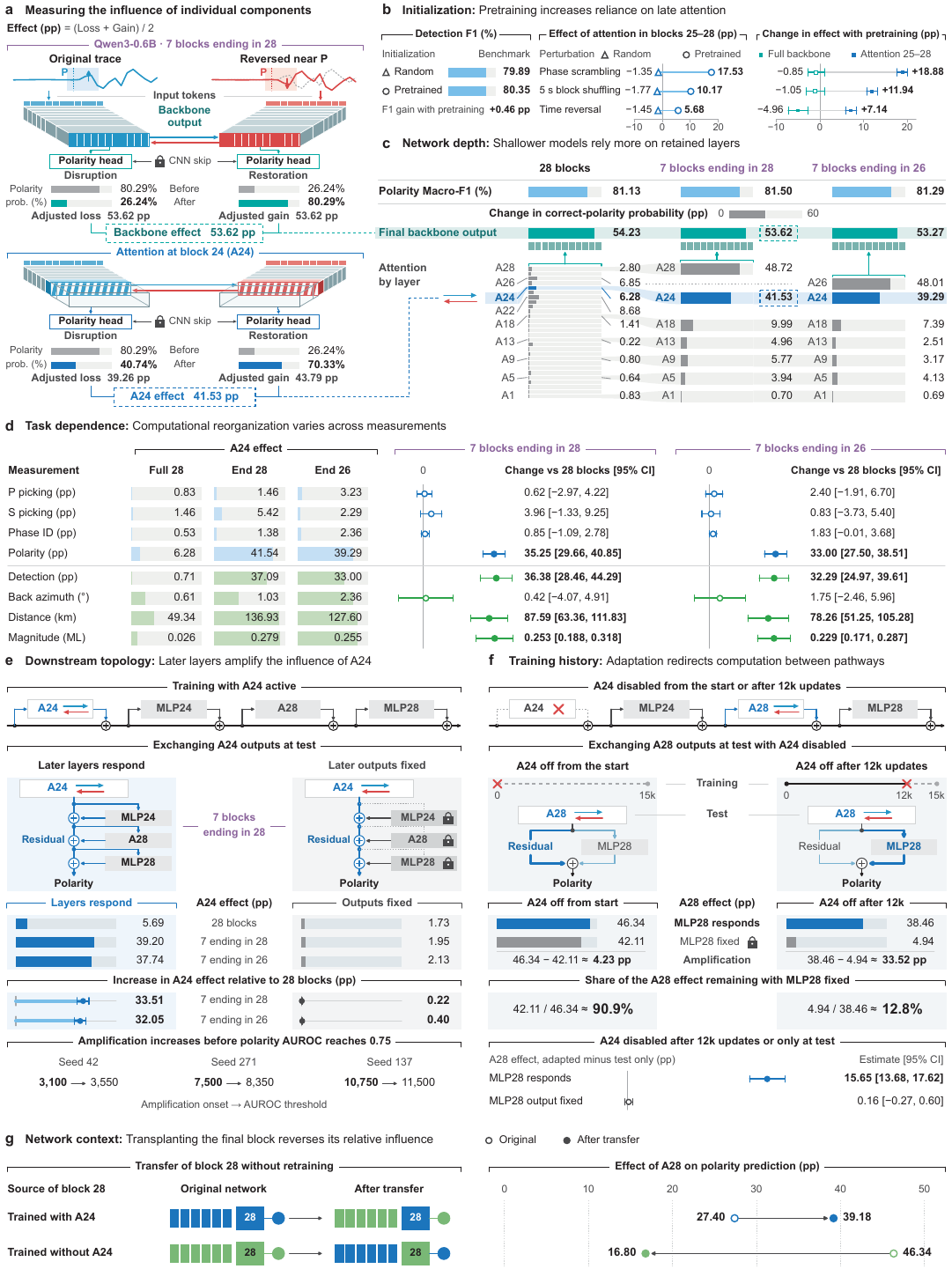}
\caption{\textbf{Computational plasticity in seismic measurement.}
\textbf{a}, Mean correct-polarity probability before (gray) and after (color) exchange. We reversed vertical motion near P, fixed the CNN skip and subtracted the off-onset effect in each direction. Backbone loss and gain use the same probabilities in reverse order.
\textbf{b}, Qwen3-1.7B detection F1 (Fig.~\ref{fig:backbone-scaling}a) and effects on correct-class probability (4,013 groups) after 8,000 matched updates. Lines link changes (pretrained minus random) for the backbone (teal) and attention in blocks~25--28 (blue).
\textbf{c}, Polarity macro-F1 (8,784 views). Effects in \textbf{a,c} include downstream responses (480 records). pp, percentage points.
\textbf{d}, A24 effects (416--512 records per measurement). Positive changes indicate greater reliance on A24 at reduced depth. Scales vary by unit. End-28 polarity, 41.54\,pp (41.53 in the layer scan).
\textbf{e}, Locks fix later attention and MLP outputs after A24 exchange, leaving residual paths open (1,152 additional events, 50,000 updates). Changes are relative to 28 blocks. Each step marks the first of two consecutive qualifying checkpoints (480 records, Methods, Polarity learning).
\textbf{f}, The lock fixes only MLP28 output after A28 exchange. Top, A24 off from the start or after 12,000 updates. Bottom, A24 off after 12,000 updates or only at test.
\textbf{g}, Final blocks swapped without retraining. \textbf{f,g}, Seed~137, 15,000 updates, A24 off at test (1,152 events). Whiskers, simultaneous 95\% intervals. Open markers on whiskers (\textbf{b,d,f}) denote intervals spanning zero.}
\label{fig:encoder-topology}
\vspace*{-7pt}
\end{figure*}

Within native SeisAct-1.7B, a single connection influenced three measurements in different ways.
Separate searches\cite{merullo2024reuse} for S picking, phase identification and first-motion polarity identified the same connection from attention in block~12 to the multilayer perceptron (MLP) in block~17.
Restoring the signal on this connection from the original waveform improved the ranking of candidate S arrivals and increased the probability assigned to the correct phase in perturbed waveforms.
The effects on S hits within 0.1\,s and phase classification accuracy were uncertain. Only polarity showed a clear gain in classification accuracy (Supplementary Figs.~4 and~5, Supplementary Table~19).
We therefore used polarity to trace how the roles of individual layers changed with depth.

Reducing Qwen3-0.6B from 28 to seven blocks preserved polarity accuracy while increasing the influence of a single attention layer more than sixfold (Fig.~\ref{fig:encoder-topology}c).
We chose seven blocks because this reduced depth by three quarters without the sharp rise in distance and magnitude errors seen with two (Fig.~\ref{fig:backbone-scaling}c).
We reversed vertical motion near the P arrival and substituted the resulting backbone output for the original.
This reduced the probability of the correct polarity by similar amounts across depths.
We tested two seven-block variants, one ending in block~28 and the other in block~26. In both, exchanging only the attention output of block~24 (A24) had a much larger effect than in the full model.
We call this redistribution of computational roles among components \emph{computational plasticity}.

The layers that gained influence differed by task.
Both shorter models also relied more heavily on A24 for detection, epicentral distance and magnitude (Fig.~\ref{fig:encoder-topology}d).
For S picking, neither showed a clear increase in sensitivity to A24.
Instead, the model ending in block~28 became more sensitive to attention in block~18 and to a joint intervention on blocks~9 and~13 (Supplementary Table~20).

The greater influence of A24 on polarity arose almost entirely from amplification by downstream layers.
To isolate their contribution\cite{mcgrath2023hydra,rushing2024selfrepair}, we repeated the exchange while holding subsequent attention and MLP outputs at their original values.
The altered A24 signal could still reach the polarity head through residual connections, but later layers could no longer amplify it.
On an independent set of events, this intervention nearly eliminated the difference between depths (Fig.~\ref{fig:encoder-topology}e and Supplementary Table~22).
We next asked when this amplification emerged during training.
Across three random seeds, amplification increased before polarity discrimination reached an AUROC of 0.75 (Supplementary Table~23).

Seven-block models could still learn polarity without A24. How they used the final block depended on when we disabled A24 (Fig.~\ref{fig:encoder-topology}f).
We set the attention output of block~24 to zero from the start of training, after 12,000 updates or only at test.
At test, we exchanged the attention output of block~28 (A28) and either allowed the final MLP (MLP28) to respond or held its output fixed.
When A24 was disabled from the start, fixing the MLP28 output left most of the A28 effect intact. When we disabled A24 partway through training, fixing the MLP28 output removed most of the effect.
To compare training histories under identical test conditions, we branched from the same checkpoint at 12,000 updates.
We disabled A24 in one branch and kept it active in the other for the rest of training. At test, we disabled A24 in both branches.
Polarity discrimination was similar, but the A28 effect was larger in the model trained without A24 after the split.
Fixing the MLP28 output nearly eliminated this difference (Supplementary Fig.~7).
Thus, in this single-seed experiment, training history shaped how strongly the final MLP amplified the influence of attention.

The influence of A28 depended on the surrounding network even when the weights of the final block were unchanged.
We swapped the final blocks of two seven-block models trained with and without A24, then evaluated both with A24 disabled and no further training\cite{yosinski2014transfer,bansal2021stitching}.
The A28 layer trained without A24 had the stronger effect on polarity in its original network and the weaker effect after transfer (Fig.~\ref{fig:encoder-topology}g and Supplementary Table~24).
This reversal illustrates \emph{computational plasticity}.
A component's contribution to a measurement depends jointly on its learned weights, the topology of the surrounding network and the network's training history.
As the remaining layers take on new roles during adaptation, models of markedly different depths can sustain similar accuracy on several seismic measurements (Fig.~\ref{fig:backbone-scaling}c).

\par\endgroup
\twocolumn[{%
\begin{@twocolumnfalse}
\begin{minipage}{\linewidth}
\captionsetup{type=table}
\centering
\caption{Seismic measurement success across input modalities and tool configurations}
\label{tab:pnw-cc-generalist-benchmark}
\begingroup
\small
\setlength{\tabcolsep}{0pt}
\renewcommand{\arraystretch}{1.42}
\newcommand{\accessmark}{\textcolor{seisacttableink}{\checkmark}}
\newcommand{\modelpair}[1]{\raisebox{-.71\baselineskip}[0pt][0pt]{#1}}
\newcommand{\modelrule}{\arrayrulecolor{black!23}\midrule[.3pt]\arrayrulecolor{black}}
\newcommand{\samplecount}[1]{{\footnotesize\(\mathit{n}=#1\)}}
\begin{tabular}{@{}
  >{\raggedright\arraybackslash\hspace{4pt}}p{.186\linewidth}
  >{\centering\arraybackslash}p{.105\linewidth}
  >{\centering\arraybackslash}p{.056\linewidth}
  >{\centering\arraybackslash}p{.065\linewidth}
  >{\centering\arraybackslash}p{.071\linewidth}
  >{\centering\arraybackslash}p{.075\linewidth}
  >{\centering\arraybackslash}p{.085\linewidth}
  >{\centering\arraybackslash}p{.089\linewidth}
  >{\centering\arraybackslash}p{.083\linewidth}
  >{\centering\arraybackslash}p{.101\linewidth}
  >{\centering\arraybackslash}p{.084\linewidth}@{}}
\toprule
& & \multicolumn{2}{c}{Input} & \multicolumn{2}{c}{Tool access} & \multicolumn{5}{c}{Measurement success (\%)} \\
\cmidrule(lr){3-4}\cmidrule(lr){5-6}\cmidrule(l){7-11}
Model & Parameters & Plot & Array & Python & SeisAct & P and S & Back az. & Distance & Magnitude & Polarity \\
& & & & & & \samplecount{394} & \samplecount{394} & \samplecount{394} & \samplecount{394} & \samplecount{285} \\
\midrule
\rowcolor{seisacttablecount}
\textbf{SeisAct} & \textbf{1.7B} & & \accessmark & & & \textbf{76.65} & \textbf{31.98} & \textbf{93.65} & \textbf{47.97} & \textbf{95.79} \\
\modelrule
& & \accessmark & & & & 72.34 & 35.03 & 97.21 & \phantom{0}0.00 & 74.74 \\
GPT-6.2 Sol & Unknown & & \accessmark & \accessmark & & 47.72 & 46.19 & 99.75 & \phantom{0}0.00 & 97.19 \\
\rowcolor{seisacttabletint}
\cellcolor{white} & \cellcolor{white} & & \accessmark & \accessmark & \accessmark & 78.17 & 31.98 & 93.65 & 47.97 & 96.84 \\
\modelrule
& & \accessmark & & & & \phantom{0}0.76 & 10.66 & 49.75 & \phantom{0}2.54 & 43.86 \\
Qwen3.5 & 27B & & \accessmark & \accessmark & & \phantom{0}7.36 & 18.02 & 60.15 & \phantom{0}7.61 & 68.07 \\
\rowcolor{seisacttabletint}
\cellcolor{white} & \cellcolor{white} & & \accessmark & \accessmark & \accessmark & 72.08 & 28.93 & 91.62 & 48.73 & 95.79 \\
\modelrule
\modelpair{GPT-6.1 Terra} & \modelpair{Unknown} & \accessmark & & & & 74.87 & \phantom{0}0.51 & 63.20 & \phantom{0}0.00 & 54.74 \\
& & & \accessmark & \accessmark & & 35.79 & 21.83 & 71.83 & \phantom{0}0.00 & 97.89 \\
\modelrule
\modelpair{DeepSeek V4.1 Flash} & \modelpair{552B} & \accessmark & & & & \phantom{0}1.78 & \phantom{0}7.61 & 54.31 & \phantom{0}0.51 & 48.77 \\
& & & \accessmark & \accessmark & & 48.73 & 40.10 & 97.21 & 31.22 & 97.54 \\
\modelrule
Kimi K3.1 Pro & 2.8T & \accessmark & & & & \phantom{0}5.58 & 11.17 & 92.39 & \phantom{0}1.02 & 54.39 \\
\modelrule
Qwen4-Max & 2.4T & \accessmark & & & & \phantom{0}5.33 & \phantom{0}4.57 & 77.66 & \phantom{0}0.00 & 46.67 \\
\bottomrule
\end{tabular}
\endgroup
\par\medskip
\begin{minipage}{\linewidth}\small
Parameter counts are nominal sizes in billions (B) or trillions (T) and refer to the backbone for SeisAct and DeepSeek V4.1 Flash. Unknown indicates that no official count was available. Ticks mark the waveform input and tools available in each run. SeisAct processed arrays directly. For GPT-6.2 Sol and Qwen3.5-27B, paired Python runs differed only in access to SeisAct. Each rate uses all requests for that task (1,861 requests in total across 394 Pacific Northwest records). Missing or invalid answers counted as failures. Success required both arrivals within 0.10\,s of their respective references, back azimuth within \(30^\circ\), epicentral distance within 50\,km, local magnitude within 0.30 or correct first-motion polarity given the reference P arrival. Supplementary Tables~29--32 report coverage, paired results and sensitivity analyses.
\end{minipage}
\end{minipage}
\end{@twocolumnfalse}
\vspace{12pt}
}]

\begingroup
\setlength{\parskip}{3pt}

\subsection*{Science System~1 and System~2}
\addcontentsline{toc}{subsection}{Science System 1 and System 2}

General-purpose language models can interpret waveform plots and write code to analyze seismic signals. To pick an arrival, however, they must decide which change in the waveform marks the onset.
The patterns that distinguish an onset from background motion vary across records and can be difficult to capture with explicit rules. A model trained on labeled arrivals can learn these patterns directly.

A single seismogram illustrates how the two approaches differ (Fig.~\ref{fig:system-one}a).
Asked to identify the P and S arrivals, GPT-6.2 Sol used Python to filter the waveform and compare vertical and horizontal ground motion.
SeisAct predicted both arrival times directly from the waveform.
We refer to this learned capacity for direct measurement as \emph{Science System~1} and to the reasoning that guides the analysis as \emph{Science System~2}.

The size comparison in Fig.~\ref{fig:backbone-scaling}b assessed waveform analysis before instruction alignment.
We chose the intermediate 1.7B backbone to support both waveform analysis and instruction following, then evaluated task selection separately in SeisAct-1.7B.
It selected exactly the requested task for 217 of 220 standard Chinese requests but was less accurate on paraphrases (Supplementary Table~28).
Task selection and measurement together took a median of 109\,ms.

\newpage
The relative performance of SeisAct and the general-purpose models varied across measurements.
On held-out Pacific Northwest earthquakes\cite{ni2023pnw}, SeisAct returned a scorable answer to every request and achieved the highest overall success rate among systems operating independently (Fig.~\ref{fig:system-one}b).
Answer coverage accounted for part of this advantage. Neither GPT-6.2 Sol nor GPT-6.1 Terra returned a numerical magnitude estimate. Sol attributed this to the absence of instrument response and amplitude calibration information.
For first-motion polarity, three of the four general-purpose models with access to waveform arrays and Python matched or exceeded SeisAct's success rate when given the P arrival time (Table~\ref{tab:pnw-cc-generalist-benchmark}).
All four were substantially less successful than SeisAct when they had to locate both arrivals themselves.

Arrival picking also revealed striking differences in how general-purpose models interpreted waveform plots.
From plots alone, both GPT models approached SeisAct's joint picking success rate, whereas the other four models rarely identified both arrivals correctly (Table~\ref{tab:pnw-cc-generalist-benchmark}).
Both GPT models performed substantially better with plots than with waveform arrays and Python, whereas DeepSeek V4.1 Flash showed the opposite pattern.
These results suggest that the ability to extract physical measurements from visual representations of scientific observations varies markedly across general-purpose models.

\twocolumn[{%
\begin{@twocolumnfalse}
\noindent\begin{minipage}{\linewidth}
\captionsetup{type=figure,font=small,skip=6pt}
\includegraphics[width=\linewidth]{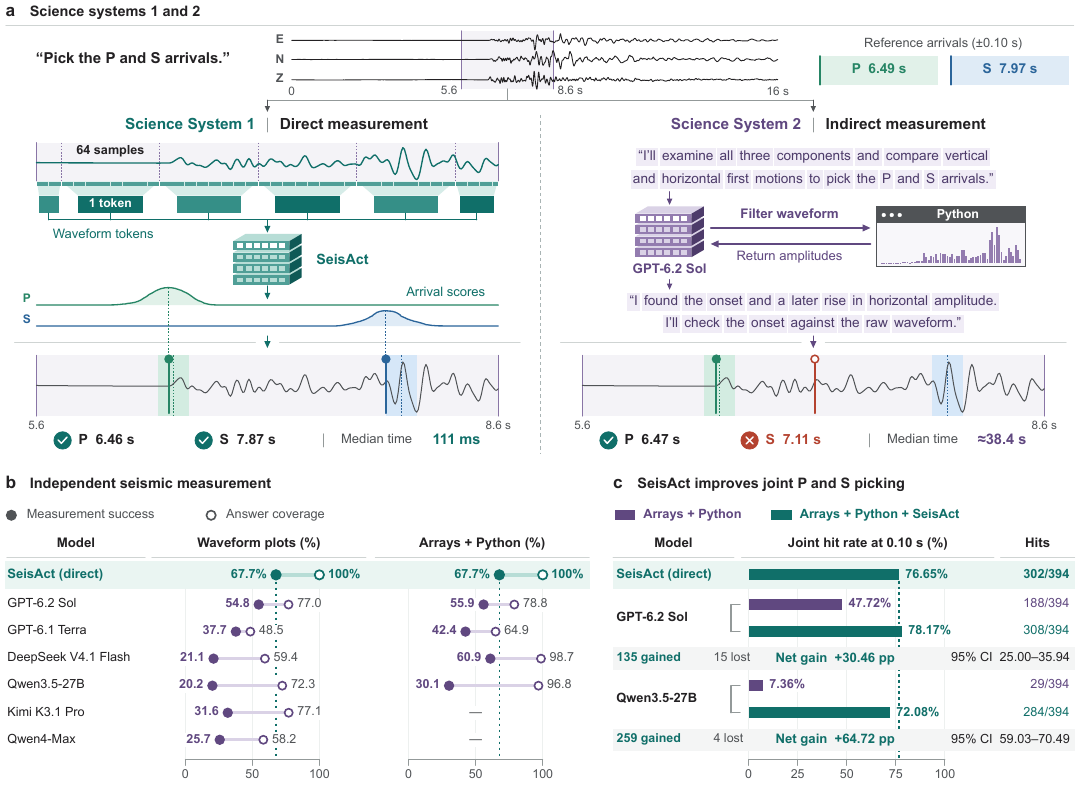}
\caption{\textbf{Direct and indirect seismic measurement on the same waveforms.}
\textbf{a}, Two approaches to picking P and S arrivals on a record from station PANH in the Pacific Northwest sampled at 100\,Hz. In direct measurement (Science System~1), SeisAct groups eight convolutional frames into one waveform token every 64 samples. Dotted lines link peaks in the P and S scores to the predicted arrivals. In indirect measurement (Science System~2), GPT-6.2 Sol uses Python to filter the waveform and checks the onset against the raw signal. The inset shows root-mean-square amplitudes of the vertical component in 0.05\,s windows after 2--25\,Hz filtering. The request and Sol's progress messages are translated from Chinese. With access to SeisAct in a separate run, Sol reported both SeisAct picks. The lower traces enlarge the shaded interval (5.6--8.6\,s). Green and blue bands mark the P and S reference windows (\(\pm0.10\)\,s), respectively. Ticks and crosses indicate hits and misses. Median picking times come from separate tests. SeisAct timings include task selection and measurement without token-guided correction on one RTX~4090 (96 of 672 calls across seven tasks). For Sol, we estimated elapsed time from event-log creation to turn completion for 394 requests, including network and Python execution time and excluding prior attempts.
\textbf{b}, Answer coverage (open circles) and measurement success (filled circles) use the same denominator, all 1,861 requests across five tasks (Table~\ref{tab:pnw-cc-generalist-benchmark}). Coverage requires a valid response. For picking, one valid time suffices for coverage, whereas success requires both picks within tolerance. The two columns compare general-purpose models using waveform plots (left) or arrays and Python (right) against the same SeisAct predictions from arrays. Dashes denote untested conditions.
\textbf{c}, Joint P and S hits on 394 Pacific Northwest records from 56 earthquakes. Paired runs used the same requests, waveform arrays and Python tools, with or without access to SeisAct. Shaded rows give hits gained and lost with access, the net change in percentage points (pp) and paired 95\% confidence intervals from 20,000 bootstrap samples of earthquakes. Dashed lines in \textbf{b,c} mark SeisAct alone.}
\label{fig:system-one}
\end{minipage}
\end{@twocolumnfalse}
\vspace{0.55\baselineskip}
}]

Access to SeisAct largely closed the gap in arrival picking (Fig.~\ref{fig:system-one}c).
With access to waveform arrays and Python alone, Sol located both arrivals much more reliably than Qwen3.5-27B.
Both models approached SeisAct's success rate when they could consult it.
Of the 365 arrival pairs returned by SeisAct, Sol reproduced 362 exactly and revised the three in which S preceded P (Supplementary Methods~S7).
For back azimuth and epicentral distance, however, Sol already scored higher than SeisAct and its success rate fell when it could consult SeisAct (Table~\ref{tab:pnw-cc-generalist-benchmark}).

\newpage
Both general-purpose models could use SeisAct's arrival picks without further training.
Arrival picking thus provides an example of scientific perception that can be learned and evaluated independently of the reasoning systems that use it.
These findings suggest a broader division of labor in scientific machine learning in which Science System~1 models provide rapid, verifiable measurements and Science System~2 models select and interpret them.

\par\endgroup
\clearpage
\section*{Discussion}
\addcontentsline{toc}{section}{Discussion}
\begingroup\linespread{0.93}\selectfont

SeisAct advances earthquake monitoring by unifying seven measurements that draw on seismic signals at widely different timescales.
Building on joint prediction\cite{mousavi2020eqtransformer,huang2026mseptformer} and waveform pretraining\cite{liu2024seislm,saad2026utrans}, SeisAct with token-guided correction achieves state-of-the-art performance overall on our unified benchmark.
Multitask learning\cite{caruana1997multitask} allows one measurement to guide another.
For example, giving greater weight to waveform features near predicted arrivals improves estimates of magnitude from the full seismogram.
This approach could improve other physically related measurements by reweighting features within a frozen model.
The shared representation also improved estimates of source depth and hypocentral distance, two quantities outside the original supervision.
Mapping how supervision transfers between measurements, as in computer vision\cite{zamir2018taskonomy}, could reveal which routine measurements help predict quantities with sparse labels.

Increasing backbone size yielded no consistent gain in measurement accuracy.
Reducing depth revealed that similar accuracy can conceal substantial changes in computation.
After adaptation, the seven-block models and the full model predicted polarity with similar accuracy. The shorter models relied much more on a retained attention layer because later layers amplified its influence.
Across three seeds, this amplification increased before the models reached our criterion for polarity discrimination.
In a separate single-seed experiment, the timing of attention removal shaped the pathways supporting polarity.
Swapping final blocks between networks with different training histories reversed which block had the stronger effect.
In continual learning, plasticity refers to the capacity to learn from new data\cite{lyle2023plasticity,dohare2024plasticity}.
Here, computational plasticity describes how layers assume new roles while the task remains fixed. Whether the same pathways emerge across runs and architectures remains open.
For pruning\cite{liu2019pruning,fang2025tinyfusion,salim2026recovery} and architecture search\cite{wang2021selection,yu2020search,xu2022interference}, ranking components in the original network alone risks overlooking smaller architectures that recover the same capability through different computations.

Reprocessing seismic archives with SeisAct could reveal how the style of faulting changes as aftershocks migrate.
From the same records, arrival times across stations would locate earthquakes\cite{tan2021catalog,chiaraluce2022suites}, while first-motion polarities combined with independently measured amplitude ratios would constrain focal mechanisms\cite{cheng2023focal}.
In regions with sparse depth information, well-located events could supply labels for a new readout of the frozen representations.
This would allow researchers to investigate how faulting varies with depth without retraining the waveform encoder.

The limits of unified measurement differ across tasks.
SeisAct led the benchmark in phase identification, yet specialized models resolved S arrivals more precisely.
The shallowest encoders preserved arrival timing but lost accuracy on distance and magnitude.
Gains in estimating source geometry varied across regions, and the readouts tended to underestimate the depths of deeper events.
Accuracy alone can also obscure the effects of pretraining, which vary with the task and training conditions\cite{wang2026conditional}.
After 8,000 updates on identical waveforms, the two Qwen models achieved similar detection F1 scores, yet the pretrained model relied more than its randomly initialized counterpart on late attention layers for earthquake records.

Finer temporal resolution near candidate arrivals could improve S picking, while combining records across stations could help separate source properties from path and site~\mbox{effects}.
Tracking pretrained and randomly initialized models to convergence could reveal whether pretraining accelerates learning, improves final accuracy or does both.

Scientific perception and reasoning may coexist within a single model. The ability of some general-purpose models to identify seismic arrivals from waveform plots with near-specialist accuracy suggests that scientific perception can emerge in multimodal language models. Its expression, however, depends strongly on how observations are presented. Scientific perception can also be learned independently and shared across reasoning systems, as demonstrated by SeisAct.
SeisAct improved picking for both models but reduced Sol's success rates for back azimuth and distance.
When estimates conflict, scientific agents\cite{bran2024chemcrow,chai2026quakemind,liu2026trace} could favor the source with higher accuracy for that measurement on independent validation data.
The same principle could extend from seismic waveforms\cite{wang2026seismollm} to spectroscopy, where an agent might request peak positions and intensities to distinguish candidate compounds.
We envisage \emph{Science System~1} models extracting verifiable quantities from observations and \emph{Science System~2} models combining them to test competing explanations.
The long-term goal is to use these measurements to link patterns across entire observational archives to the physical processes that produced them.
\par\endgroup

\section*{Methods}
\addcontentsline{toc}{section}{Methods}

\begin{figure*}[!t]
\centering
\captionsetup{hypcap=false}
\includegraphics[width=\textwidth]{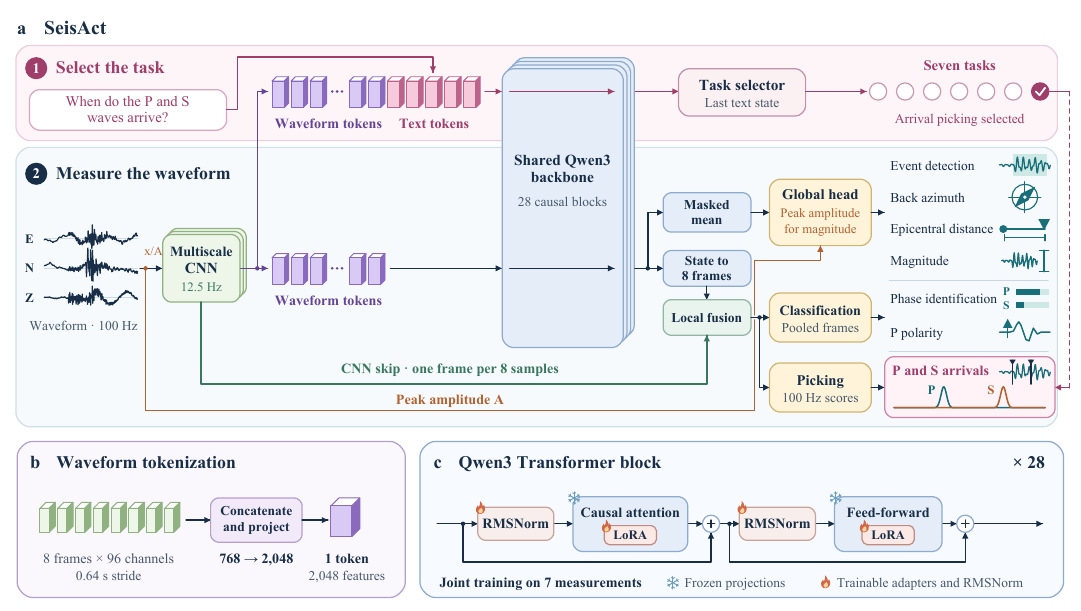}
\caption{\textbf{Task selection and seismic measurement with a shared encoder.}
\textbf{a}, Waveform tokens (purple) precede instruction tokens (pink) in the first pass. The selector reads the final instruction state. The dashed line marks the output requested in the example, P and S arrival times. In the second pass, the encoder receives only waveform tokens. The two local heads also receive convolutional features through the green connection. The orange path carries peak amplitude \(A\) to the magnitude branch alone. Task identifiers bypass the first pass. Traces are centered for display. Output symbols and score curves are schematic.
\textbf{b}, Eight consecutive convolutional frames form one waveform token.
\textbf{c}, During joint training on the seven measurements, snowflakes mark frozen projections and flames mark trainable adapters and normalization parameters. Instruction training subsequently updated the base model. Final adaptation updated only the fusion layer and the three measurement heads.}
\label{fig:seisact-architecture}
\end{figure*}

\subsection*{Unified seismic measurement}
\addcontentsline{toc}{subsection}{Unified seismic measurement}

SeisAct performs seven tasks on single-station seismograms using one
waveform encoder and three measurement heads
(Fig.~\ref{fig:seisact-architecture}a).
The global head detects earthquakes and estimates back azimuth,
epicentral distance and magnitude. Back azimuth is the direction
from the station to the epicenter, measured clockwise from north.
The local classification head distinguishes P from S in single-phase
windows and classifies P-wave first motion as up or down.
The picking head estimates P and S arrival times separately, giving
eight scored outputs across the seven tasks.

SeisAct separates task selection from measurement. For a natural-language
request (Table~\ref{tab:pnw-cc-generalist-benchmark}), the encoder first
processes the waveform and instruction together. A selector identifies the
requested tasks from the final instruction state. The same
encoder then processes the waveform alone for measurement.
In the unified benchmark (Table~\ref{tab:unified-seven-task-benchmark}),
we supplied task identifiers to bypass the first pass and isolate
measurement accuracy. For polarity, the reference P onset was an input.
For magnitude, we scored predictions against the catalog local
magnitude \(M_\mathrm{L}\).

Let \(x\in\mathbb{R}^{3\times T}\) denote a three-component waveform
of \(T\) samples, \(A\) its peak absolute amplitude and \(m\) the masks
for valid components and times. Both passes use the normalized
waveform \(x/A\). Given instruction \(q\), the first
pass \(R\) selects the task set \(\mathcal S\). In the second pass,
the encoder \(E\) produces contextual waveform states \(H\) and local
convolutional features \(C\). The readout \(D_t\) for each selected
task \(t\) yields the prediction \(\hat y_t\).
\[
\begin{aligned}
 \mathcal S &= R(x/A,m,q),\quad (H,C)=E(x/A,m),\\
 \hat y_t &= D_t(H,C,A,m),\quad t\in\mathcal S .
\end{aligned}
\]
All three heads use \(H\), and both local heads also use \(C\).
Only the magnitude readout uses \(A\).

\subsection*{Waveform datasets and preprocessing}
\addcontentsline{toc}{subsection}{Waveform datasets and preprocessing}

We trained on 1,370,915 earthquake records from STEAD,
PNW, CEED--NCEDC, KiK-net and MLAAPDE%
\cite{mousavi2019stead,ni2023pnw,zhu2025ceed,ncedc2014archive,nied2019kiknet,cole2023mlaapde}
and 186,773 noise records from STEAD.

We linked records of the same earthquake across stations and catalogs
using event identifiers, origin times and locations. We grouped noise
records by station and day. Each group belonged to one set (training,
validation or test) across all tasks
(Supplementary Methods~S1).
Supplementary Fig.~1 maps the training stations.

\begin{figure}[!t]
\captionsetup{skip=5pt}
\centering
\includegraphics[width=\columnwidth]{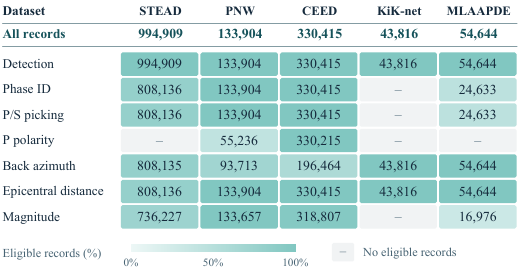}
\caption{\textbf{Task supervision across five seismic datasets.}
Each cell counts the training records eligible for one task. Shading gives the fraction of training records in that dataset eligible for the task. A record can contribute to several rows but counts only once per row. Supplementary Methods~S1 distinguishes records from input windows and training draws.}
\label{fig:training-supervision}
\end{figure}

Available labels determined which tasks each record supported
(Fig.~\ref{fig:training-supervision}). All five datasets supplied
epicentral distances, but only PNW and CEED--NCEDC supplied
first-motion polarities. Each training view paired a record with
a target for a specific task. The 1,557,688 records yielded 9,583,124
such views. For example, a record with both
P and S labels provided two views for phase identification,
one per phase.

We resampled MLAAPDE records from 40 to 100\,Hz to match the other
datasets. For all sources, we ordered the components east, north and
vertical and masked missing or silent channels and padding.

We sampled training views with replacement, selecting a window at each draw.
Training used full records for detection and regression and windows of
30, 8 and 4\,s for picking, phase identification and polarity, respectively.
Validation and test windows were fixed.
For picking and correction, we measured arrival times from the start
of each 60\,s evaluation window (Supplementary Methods~S1).

Within each window, we divided all three components by the peak
absolute amplitude \(A\) over valid channels and times to preserve
their relative amplitudes. We supplied \(A\) to the magnitude
head in each source's recording units (Supplementary Methods~S1).

\subsection*{SeisAct architecture}
\addcontentsline{toc}{subsection}{SeisAct architecture}

\textbf{Waveform tokenization.}
SeisAct groups convolutional frames into tokens to shorten the
Transformer input. A direct path from the frames to the fusion layer preserves
timing cues for both local heads (Fig.~\ref{fig:seisact-architecture}a,b).
We adapted the multiscale convolutions and temporal grouping of
SeisMoLLM\cite{wang2026seismollm} and independently initialized all four
convolutional stages. Each stage normalizes features across channels
at each time step. A combined stride of eight samples converts
the 100\,Hz waveform into 96-dimensional frames \(c_i\) at 12.5\,Hz.

For each token \(j\), the columns of \(C_j=[c_{8j},\ldots,c_{8j+7}]\)
represent eight consecutive frames. Each row tracks one feature across
the eight frames. We concatenate the rows to form a 768-dimensional
vector \(a_j\). The input projection
\[
 z_j=\mathrm{LayerNorm}(W_z a_j+b_z)
\]
produces a 2,048-dimensional token every 64 samples (0.64\,s).
Overlapping receptive fields allow neighboring tokens to share
information from the same samples
(Supplementary Methods~S1).

\textbf{Shared language-model backbone.}
The 28 causal Transformer blocks of Qwen3-1.7B-Base\cite{yang2025qwen3}
map the tokens \(z_j\) to contextual states \(h_j\) shared by all three
heads (Fig.~\ref{fig:seisact-architecture}c).
A token is valid if at least one of its eight frames is valid.
We assign consecutive positions to valid tokens for rotary position
embeddings.

\textbf{Global measurements.}
The global head summarizes the waveform by averaging contextual states
over valid tokens, \(\bar h=\sum_j v_jh_j/\sum_jv_j\), where \(v_j\)
indicates whether token \(j\) is valid. It projects \(\bar h\) to 128
features and applies a GELU activation followed by a linear readout
for event detection, back azimuth, epicentral distance and magnitude.
Only the magnitude branch adds a projection of \(\log_{10} A\) before
activation to restore the amplitude scale removed by normalization.

\textbf{Local measurements.}
To align each token with its eight frames, we project \(h_j\) to 768
features and reshape them into eight 96-dimensional vectors
\(u_{8j},\ldots,u_{8j+7}\), one per frame.
At each valid frame \(i\), the fusion layer concatenates (\(\Vert\))
the convolutional features \(c_i\) and contextual features \(u_i\)
and computes
\[
 f_i=\mathrm{GELU}\bigl(\mathrm{LayerNorm}
      (W_f[c_i\Vert u_i]+b_f)\bigr).
\]

Each local head independently upsamples the fused features from
12.5 to 100\,Hz in three stages, doubling the sampling rate at each
stage. The classifier averages features over valid samples to predict
phase and polarity. The picker produces separate P and S scores at each sample.
For a 60\,s waveform, 750 valid frames form 94 tokens, the last of
which contains six valid frames. The picker returns 6,000 scores per
phase at 0.01\,s intervals. The 0.1\,s tolerance applies only to
evaluation (Supplementary Methods~S1).

\textbf{Instruction-based task selection.}
The first pass takes a start token, the valid waveform tokens and the
instruction tokens, in that order (Fig.~\ref{fig:seisact-architecture}a).
With causal attention, instruction tokens can attend to the waveform,
while waveform states remain independent of the instruction.
A linear layer with seven sigmoid outputs maps the final instruction
state to task probabilities \(p_t\). The selector returns
\(\mathcal S=\{t:p_t\geq0.5\}\) or, if this set is empty, the most
probable task. The second pass uses only the waveform tokens.
For magnitude, the scale named in the instruction (ML, MD or MW)
selects a single estimate from the magnitude head (Supplementary Methods~S1).

\subsection*{Multitask training and\\instruction alignment}
\addcontentsline{toc}{subsection}{Multitask training and instruction alignment}

\textbf{Multitask objective.}
Picking contributes one loss term per labeled phase per valid
sample. Other tasks contribute one per valid view. To weight all
\(n\) tasks equally, we averaged losses within and then across tasks,
\[
 \mathcal L_{\rm wave}=\frac{1}{n}\sum_{t=1}^{n}
 \frac{\sum_{i\in V_t}\ell_{ti}}{\max(1,|V_t|)} .
\]
Here \(n=7\) and \(V_t\) indexes the valid loss terms \(\ell_{ti}\)
for task \(t\) across devices and microbatches.
We used binary cross-entropy for event detection and for picking
with Gaussian arrival targets, and categorical cross-entropy for phase
and polarity. We used cosine loss for back azimuth and Huber losses
for \(\log(1+d)\) and magnitude on the labeled scale.
Here \(d\) is epicentral distance in kilometers (Supplementary Methods~S1).

\textbf{Joint training on seven measurements.}
We first trained a shared encoder with one readout per task using
waveforms alone (Fig.~\ref{fig:unified-measurements}b).
With Qwen frozen, we optimized the convolutional encoder,
projections, fusion layer and readouts. We then also updated
low-rank adapters (LoRA)\cite{hu2022lora} and RMSNorm parameters
in all 28 Transformer blocks while keeping the base projection
matrices fixed (Fig.~\ref{fig:seisact-architecture}c).

\textbf{Instruction alignment.}
For single-task questions in Chinese, we trained a selector alone
and then jointly with LoRA. We removed this initial selector and trained
the model to generate a task token for each question or direct request.
We updated the base Transformer blocks and kept LoRA fixed during
both task-token generation and the subsequent training of a selector for task sets.

We trained a new selector for inference, with one binary output per
task so that requests could name multiple tasks in any order.
We combined binary cross-entropy for task selection with the mean
loss over requested measurements. We resumed from the selected
checkpoint with additional requests labeled only by task, covering
all 127 non-empty task sets. In both runs of task-set training, we
selected checkpoints by exact set accuracy on validation requests,
breaking ties by fewer omissions (Supplementary Methods~S1).

\textbf{Final three-head adaptation.}
We initialized three new heads to replace the seven readouts.
We kept the convolutional skip and reused the learned fusion weights.
With the aligned encoder and selector frozen, we optimized only
the heads and fusion layer using \(\mathcal L_{\rm wave}\).

\textbf{Training schedule.}
Waveform training and final adaptation used 32 views per task
per update. We kept Qwen frozen for the first 1,000 waveform
updates. The prespecified 7,000 updates of final adaptation produced
native SeisAct, which we froze for token-guided correction
(Supplementary Methods~S1).

\begingroup
\setlength{\parskip}{2pt}
\subsection*{Token-guided correction}
\addcontentsline{toc}{subsection}{Token-guided correction}

Token-guided correction (TGC) uses waveform tokens to propose
changes to native predictions and calibrated decision rules to
accept or reject them (Fig.~\ref{fig:unified-measurements}c).
We froze the encoder, fusion layer and measurement heads.
We corrected arrival times and local magnitude independently,
leaving the other five tasks unchanged.

\textbf{Arrival times.}
For P and S separately, we trained an interval ranker and a
sample-level refiner, averaging probabilities over three fits of each.
The ranker scored 0.64\,s intervals using projected block~7 states,
convolutional features, native phase scores and local energy changes.
The ranker proposed the highest-scoring interval at least three
positions from the original. If its probability minus one quarter of
the original interval's probability reached a calibrated threshold,
we moved the pick to the native phase peak in the proposed interval.
Otherwise we kept the original pick.

The refiner used neighboring intervals as context to propose a
sample within the selected interval. Logistic models estimated the
probabilities of gaining or losing a hit. We accepted a shift if the
predicted net gain, averaged over the 0.1 and 0.5\,s tolerances,
reached its threshold. We then used the mean predicted hit
probability to decide whether to report the pick (Supplementary Methods~S3).

\textbf{Local magnitude.}
From the unthresholded native scores, we located the strongest P
peak and the strongest S peak at least 0.25\,s later. Starting with
the token containing each peak, a fixed rule selected two consecutive
tokens for P and eight for S. We used P alone if no S sample
qualified. We doubled the weight of valid tokens in the
union \(U\) of these windows, counting overlaps once.
\[
 w_j=v_j(1+\mathbf{1}_{j\in U}),\qquad
 \bar h_U=\frac{\sum_j w_j h_j}{\sum_j w_j}.
\]
With \(\log_{10}A\) fixed, we replaced \(\bar h\) with \(\bar h_U\) in the
frozen magnitude readout. We applied the resulting magnitude shift
only if a fitted logistic gate reached its threshold. A control with its own gate
reweighted the same number of consecutive tokens immediately before
the P token. If too few tokens preceded P, the control window began
at the first token and could overlap the arrival window.

\textbf{Calibration.}
Among development picks in the correct interval, we allowed the
ranker to move at most 0.75\% to another interval. For each phase
and dataset, the reference rule applied the native threshold to the
peak phase score in the interval selected before refinement.
On the same refined times, we chose the threshold that maximized
mean development F1 without lowering F1 or increasing the number
of incorrect reports at either tolerance relative to this rule.
We fitted and calibrated the magnitude gates on disjoint INSTANCE
validation events, minimizing MAE without increasing RMSE
(Supplementary Methods~S3).

\subsection*{Construction of the unified\\seismic benchmark}
\addcontentsline{toc}{subsection}{Construction of the unified seismic benchmark}

\textbf{Test records.}
All models shared test windows, labels~and scoring weights within
each task (Table~\ref{tab:unified-seven-task-benchmark}).
We excluded INSTANCE\cite{michelini2021instance} events with
unverifiable identities or potential matches in any split of the
five training catalogs. We added eligible records to held-out data
from STEAD, PNW, CEED--NCEDC and MLAAPDE. We assigned each event and
its records to one source per task
(Supplementary Table~1).

\textbf{Benchmark weights.}
We weighted classes equally for detection, phase identification and
polarity. We grouped earthquake records by signal-to-noise ratio
at the labeled onset for phase identification and at the P onset for
detection, polarity and P picking. Noise formed one bin. We binned S
picks by S--P interval and regressions by target value.
After merging sparse bins, we held bin totals fixed and gave each
dataset equal weight per task. Within bins, we divided each dataset's
share equally among groups, then each group's share equally among records (Supplementary Methods~S2).

\textbf{Model inputs and calibration.}
SeisAct received task identifiers. We adapted input lengths for
baselines and derived their phase scores from peak P and S probabilities.
All polarity models and MagNet used reference P times.
We set detection, P and S thresholds per model and source by maximizing
unweighted validation F1 (0.1\,s for picking). We scored the same picks
at both tolerances and calibrated TGC separately
(Supplementary Methods~S2 and S3).

\textbf{Scoring and ranking.}
F1 used pooled weighted counts. Missing and out-of-tolerance
picks counted as false negatives. The latter also counted as false
positives. We separately counted unweighted hits within tolerance
before applying the pick reporting threshold.
For back azimuth, weighted MAE and RMSE used the shortest arc
(Supplementary Methods~S2).
We ranked each SeisAct version separately on 17 unrounded metrics.

\subsection*{Backbone controls}
\addcontentsline{toc}{subsection}{Backbone controls}

\textbf{Initialization.}
We trained a bidirectional Transformer and two Qwen3-1.7B models
with the same three-head design, updating all blocks on identical
batches for 8,000 steps. The Qwen models differed only in
initialization (random or pretrained). We continued the pretrained model for 2,000 more
steps (Fig.~\ref{fig:backbone-scaling}a and Supplementary Table~9).

\textbf{Size and depth.}
Before instruction alignment, we compared seven-head Qwen3 models
(0.6B, 1.7B and 4B) with matched sampling, token stride and LoRA
settings. For Qwen3-0.6B we matched waveform exposure across 28,
14, seven and two blocks, retaining the original block numbers.
We evaluated the 4B model at 49,000 updates and the other size
and depth variants at 50,000
(Fig.~\ref{fig:backbone-scaling}b,c).

\textbf{Temporal context.}
In blocks~1 and~28 of the two-block model, we fixed the attention
window throughout training and testing. Both blocks were frozen for
1,000 updates, then trained in full through update 50,000.
We used the checkpoints with lowest validation loss, at 50,000
updates for windows of one or 16 tokens and 49,000 for all tokens
up to and including the current one (Fig.~\ref{fig:backbone-scaling}d, Supplementary
Fig.~3b,c and Supplementary Methods~S5).

\newpage
\setlength{\parskip}{7pt}
\subsection*{Mechanistic interventions}
\addcontentsline{toc}{subsection}{Mechanistic interventions}

\textbf{Activation exchange.}
With weights fixed, we exchanged activations between runs on intact
and perturbed versions of the same waveform\cite{zhang2024patching}.
The exchange targeted a single connection\cite{goldowskydill2023path},
a sublayer output, all final waveform states or their projections
onto eight directions derived from onset perturbations\cite{geiger2024alignments}. Primary exchanges kept
the convolutional skip intact and the amplitude input fixed.
The bidirectional effect \(B\) measures sensitivity to the exchange%
\cite{makelov2024illusion}. It averages
the gain from restoring intact activations and the loss from inserting
perturbed ones. For local perturbations, we repeated the exchange with the perturbation
applied away from the onset and subtracted this control effect (Supplementary Figs.~6a and 8).

\textbf{Model comparisons.}
In native SeisAct, we screened and tested connections on disjoint
groups (Supplementary Tables~16--19). For detection, we exchanged
the outputs of all four attention layers in blocks 25--28 together
between intact and perturbed runs of each 8,000-step Qwen control.
For polarity, we reversed vertical motion near P
and compared the 28-block Qwen3-0.6B model with seven-block variants ending
in block~28 or~26 (Fig.~\ref{fig:encoder-topology}a--d).
For the full backbone, we calculated the polarity effect from the loss
alone. With the skip fixed, restoring all original waveform states
gives an equal gain (Fig.~\ref{fig:encoder-topology}a).

\textbf{Downstream amplification.}
After exchanging block~24 attention (A24), we let later sublayers respond
or fixed their outputs at pre-exchange values in the receiving run.
Both conditions preserved residual additions. We computed
\(\mathcal A=B_{\rm free}-B_{\rm fixed}\) at each depth and
subtracted full-depth estimates from seven-block estimates.
We also allowed only attention or only MLPs to respond
(Fig.~\ref{fig:encoder-topology}e, Supplementary Fig.~7c and
Supplementary Table~22).

\textbf{Polarity learning.}
We evaluated seven-block models on 480 events every 50 updates in
two restarts and every 250 in one continuation. Discrimination required
AUROC \(\geq0.75\). For the A24 effect and amplification, we assessed
each increase from the starting checkpoint separately. Its simultaneous
confidence interval had to lie entirely above zero. Intervals covered
measures and contrasts across checkpoints within each run and readout,
with a Bonferroni correction across polarity, detection and S picking.
Each milestone was the first of two consecutive checkpoints meeting
its criterion. We prespecified the criteria for seed~137 and applied them
retrospectively to the restarts (Supplementary Methods~S6 and Supplementary Fig.~7a,b).

\textbf{Training history.}
In separate seven-block runs with seed~137, we zeroed the
attention output of block~24 or~13 before residual addition starting
at the first update. For delayed A24 removal, we branched from a
checkpoint with A24 active at update 12,000 and trained both branches
on identical samples through update 15,000.
We disabled A24 in one branch during training and testing and in
the other only at test. For block~28 attention (A28), we computed
\(\mathcal A\) by fixing only the final MLP output in the constrained
run (Fig.~\ref{fig:encoder-topology}f
and Supplementary Fig.~7d--f).

At update 15,000 we swapped the final blocks of models trained
with and without A24 from the outset. We disabled A24 in both
models and evaluated them without retraining (Fig.~\ref{fig:encoder-topology}g and Supplementary
Table~24).

\textbf{Statistical inference.}
We scored candidate rank, pre-threshold hits, class probability and
accuracy separately. Paired bootstrap intervals used event or noise
groups, with 4,000 draws for most analyses and 10,000 for layer-position
controls (Supplementary Methods~S6).

\begingroup\linespread{1.05}\selectfont
\subsection*{Direct measurement and\\tool-assisted reasoning}
\addcontentsline{toc}{subsection}{Direct measurement and tool-assisted reasoning}

\textbf{Instruction following.}
We timed both passes without TGC on one RTX~4090 (224 single-task
requests, three repeats each, Fig.~\ref{fig:system-one}a).
Excluding four records sharing events with the regional test left
220 records for wording tests. We scored exact selection separately from overall
single-task success, which required both correct selection and an
accurate measurement.
For multi-task requests, we presented the tasks in their original and
reversed orders and scored only exact set selection (Supplementary Methods~S7 and Supplementary Table~28).

\textbf{Independent measurement.}
Five Chinese prompts yielded 1,861 requests on 394 Pacific Northwest
records from 56 held-out earthquakes\cite{ni2023pnw}. Native SeisAct used arrays. Six general-purpose models analyzed
plots alone and four also analyzed arrays with offline Python in separate runs
(Fig.~\ref{fig:system-one}b and Table~\ref{tab:pnw-cc-generalist-benchmark}).

\textbf{Access to SeisAct.}
For GPT-6.2 Sol and Qwen3.5-27B, paired Python runs differed only in
access to SeisAct (Fig.~\ref{fig:system-one}c).
Missing or invalid answers counted as failures. We checked post hoc
whether Sol submitted each pair of SeisAct picks unchanged.

\textbf{Scoring.}
Coverage and success rates used all eligible requests. For picking,
one valid time sufficed for coverage. Success required both picks within 0.10\,s of their references.
Paired 95\% intervals used 20,000 earthquake bootstrap draws retaining all
stations and requests (Supplementary Tables~29--32).

\textbf{Additional tests.}
Sol received identical onset features for 384 STEAD events\cite{mousavi2019stead} with or
without SeisAct picks, scores and indicators of whether each phase met its reporting threshold
(Supplementary Methods~S7 and Supplementary Table~33).

On INSTANCE\cite{michelini2021instance}, Sol and Qwen3.5-27B reviewed
SeisAct picks blind to labels and could abstain. We flagged events
with missing picks, reversed or coincident arrivals, competing peaks
or low confidence. We compared each model with a fixed rule on
400 flagged events, 100 unflagged events and 150 noise windows
(Supplementary Tables~34 and~35).

\par\endgroup
\newpage
\begingroup\linespread{1.06}\selectfont
\setlength{\parskip}{6pt}
\subsection*{Transfer of frozen waveform representations}
\addcontentsline{toc}{subsection}{Transfer of frozen waveform representations}

\textbf{Source geometry.}
With SeisAct frozen and TGC off, we fitted a tree ensemble on INSTANCE
to predict depth and hypocentral distance from the seven task outputs,
predicted P--S interval and log peak amplitude
(Fig.~\ref{fig:unified-measurements}d).

\textbf{Residual corrections.}
With tree predictions fixed, we fitted ridge regressions to the same
out-of-fold residuals from fourfold cross-validation.
We compared the original predictors alone with two augmented sets.
Each added 64 principal components, derived from mean convolutional
features in one set and mean final waveform states in the other
(Supplementary Methods~S4 and Supplementary Table~6).

\textbf{Validation and transfer.}
We compared MAE with and without final states on 5,353 events at
196 stations held out from readout development. Paired bootstraps by event and by station
(20,000 draws each) gave 97.5\% intervals for MAE differences.
We explored how well the readouts ranked depths in two groups \mbox{(\(<30\) and \(\geq30\)\,km)}.
Within each depth group and station bootstrap sample, we averaged
Spearman's \(\rho\) across three fits.
Below 30\,km we pooled predictions across fits for medians in 5\,km bins.
We tested the fixed readouts on 8,775 events from four other sources
(Supplementary Methods~S4 and Supplementary Table~7).

\subsection*{Computational resources}
\addcontentsline{toc}{subsection}{Computational resources}
Training and evaluation used an estimated 2,950 GPU-hours on a single
eight-GPU node with an aggregate theoretical peak performance
of 7.9\,PFLOP/s in dense BF16 arithmetic.
The training jobs that produced SeisAct-1.7B accounted for
451 GPU-hours, with 402 for waveform training and 49 for
instruction alignment and final three-head adaptation.
These totals include paired variants, validation and model export
within the recorded training steps.
The remaining GPU-hours covered separate model comparisons,
mechanistic interventions and stand-alone evaluations.
For each Slurm job step, we multiplied
the hours elapsed by the number of GPUs allocated. We reconstructed
interrupted runs from training logs and checkpoint timestamps.
We excluded idle reservations, exploratory runs and computations
on other hardware.

\newpage
\setlength{\parskip}{10pt}
\section*{Data availability}
\addcontentsline{toc}{section}{Data availability}
Training data came from
\href{https://github.com/smousavi05/STEAD}{STEAD}\cite{mousavi2019stead},
\href{https://github.com/niyiyu/PNW-ML}{PNW-ML}\cite{ni2023pnw},
\href{https://huggingface.co/datasets/AI4EPS/CEED}{CEED--NCEDC}\cite{zhu2025ceed,ncedc2014archive},
\href{https://doi.org/10.5066/P96FABIB}{MLAAPDE}\cite{cole2023mlaapde,cole2022mlaapdedata}
and \href{https://doi.org/10.17598/NIED.0004}{KiK-net}\cite{nied2019kiknet}.
Access to KiK-net surface and borehole waveforms requires
\href{https://www.kyoshin.bosai.go.jp/en/}{registration} with Japan's
National Research Institute for Earth Science and Disaster Resilience (NIED).
Redistribution, sale or alteration of the files requires NIED authorization.
We used \href{https://doi.org/10.13127/instance}{INSTANCE}\cite{michelini2021instance,michelini2021instancedata}
for evaluation and readout development (Supplementary Methods~S2 and S4).
STEAD and INSTANCE are licensed under \href{https://creativecommons.org/licenses/by/4.0/}{CC BY 4.0}.

The wording test used 20 records from China's
\href{https://data.earthquake.cn/datashare/report.shtml?PAGEID=bigearthqauke_event}{National Earthquake Data Center}\cite{cencnedcmajorwaveforms}
(archive IDs 12, 13, 18, 19, 20, 22, 24, 25, 26, 28, 33 and 34, sign-in required).
Pacific Northwest waveforms and event metadata are available from
\href{https://service.earthscope.org/fdsnws/dataselect/}{EarthScope}
(network CC)\cite{cvo2001cc} and
\href{https://earthquake.usgs.gov/data/comcat/}{USGS ComCat}
(contributor UW)\cite{usgs2017comcat}, respectively.
Supplementary Fig.~1 uses the \href{https://www.generic-mapping-tools.org/remote-datasets/earth-relief.html}{GMT Earth relief grid}\cite{tozer2019srtm15}.

The unified benchmark includes record identifiers, window boundaries,
labels, scoring weights, thresholds and predictions for
Table~\ref{tab:unified-seven-task-benchmark} but excludes raw waveforms.
The Zenodo identifiers are \href{https://doi.org/10.5281/zenodo.25586812}{\mbox{10.5281/zenodo.25586812}}
for the benchmark and \href{https://doi.org/10.5281/zenodo.25586814}{\mbox{10.5281/zenodo.25586814}}
for the source data underlying the figures and tables.

\section*{Code availability}
\addcontentsline{toc}{section}{Code availability}
\begingroup
\urlstyle{same}
\noindent\textbf{Code and environment}\\
\url{https://github.com/ScienceOne-AI/SeisAct}\\[2pt]
\textbf{Model weights}\\
\url{https://huggingface.co/ScienceOne-AI/SeisAct}\par
\endgroup

SeisAct builds on Qwen3-1.7B-Base\cite{yang2025qwen3} (Apache 2.0).
Training used Python 3.10.16, \href{https://pytorch.org/}{PyTorch} 2.6.0,
\href{https://github.com/huggingface/transformers/tree/v4.51.3}{Transformers} 4.51.3 and
\href{https://github.com/huggingface/peft/tree/v0.15.2}{PEFT} 0.15.2.
Supplementary Methods~S2 lists the 11 baseline models and their checkpoints
from \href{https://pypi.org/project/seisbench/0.12.7/}{SeisBench}\cite{woollam2022seisbench}
and the model releases. We accessed hosted models through the
\href{https://github.com/openai/codex}{Codex CLI} and enabled two of them to call
SeisAct using the \href{https://github.com/modelcontextprotocol/python-sdk}{Model Context Protocol Python SDK}
(Supplementary Methods~S7).

\endgroup
\endgroup
\clearpage
\setlength{\parskip}{0pt}
\begingroup\fontsize{9.1}{11.5}\selectfont

\endgroup

\begingroup
\makeatletter
\renewcommand{\section}{\@startsection{section}{1}{\z@}%
  {-9pt plus -2pt minus -1pt}{4pt}{\normalfont\large\sffamily\bfseries}}
\makeatother
\section*{Acknowledgments}
\addcontentsline{toc}{section}{Acknowledgments}
We thank NIED for the KiK-net surface and borehole records
(\href{https://doi.org/10.17598/NIED.0004}{10.17598/NIED.0004}),
the Northern California Earthquake Data Center for the original
waveforms and metadata in the CEED subset
(\href{https://doi.org/10.7932/NCEDC}{10.7932/NCEDC}) and the
\href{https://data.earthquake.cn/}{China Earthquake Networks Center, National Earthquake Data Center}
for the event waveforms used in the wording test.
EarthScope Consortium provided access to the CC waveforms through
the NSF National Geophysical Facility (NSF award 2435260).
We also thank ScienceOne AI for providing computational resources for this study.

\section*{Author contributions}
\addcontentsline{toc}{section}{Author contributions}

{\small
Zicheng Gai and Jiahao Zhao conceived the study.
Zicheng Gai, Jiahao Zhao and Jingyi Wang wrote the manuscript.
Jingyi Wang, Jiale Tang and Zicheng Gai curated the initial datasets.
Zicheng Gai led the development of SeisAct, the design and execution
of the experiments, and the analysis of the results, with contributions
from Jiahao Zhao and Jingyi Wang.
Nan Xu and Daniel Dajun Zeng supervised the study and reviewed the results.\par}

\section*{Competing interests}
\addcontentsline{toc}{section}{Competing interests}
The authors declare no competing interests.
\endgroup


\begin{thebibliography}{99}
\addcontentsline{toc}{section}{References}
\setlength{\itemsep}{1.55pt plus 0.4pt}
\interlinepenalty=10000
\raggedright

\bibitem{perol2018perol}
Perol, T., Gharbi, M. \& Denolle, M.
\newblock \href{https://doi.org/10.1126/sciadv.1700578}{Convolutional neural network for earthquake detection and location}.
\newblock \emph{Sci. Adv.} \textbf{4}, e1700578 (2018).

\bibitem{mousavi2019cred}
Mousavi, S.~M., Zhu, W., Sheng, Y. \& Beroza, G.~C.
\newblock \href{https://doi.org/10.1038/s41598-019-45748-1}{CRED: a deep residual network of convolutional and recurrent units for earthquake signal detection}.
\newblock \emph{Sci. Rep.} \textbf{9}, 10267 (2019).

\bibitem{mousavi2020eqtransformer}
Mousavi, S.~M., Ellsworth, W.~L., Zhu, W., Chuang, L.~Y. \& Beroza, G.~C.
\newblock \href{https://doi.org/10.1038/s41467-020-17591-w}{Earthquake transformer---an attentive deep-learning model for simultaneous earthquake detection and phase picking}.
\newblock \emph{Nat. Commun.} \textbf{11}, 3952 (2020).

\bibitem{mousavi2020magnet}
Mousavi, S.~M. \& Beroza, G.~C.
\newblock \href{https://doi.org/10.1029/2019GL085976}{A machine-learning approach for earthquake magnitude estimation}.
\newblock \emph{Geophys. Res. Lett.} \textbf{47}, e2019GL085976 (2020).

\bibitem{mousavi2023review}
Mousavi, S.~M. \& Beroza, G.~C.
\newblock \href{https://doi.org/10.1146/annurev-earth-071822-100323}{Machine learning in earthquake seismology}.
\newblock \emph{Annu. Rev. Earth Planet. Sci.} \textbf{51}, 105--129 (2023).

\bibitem{ross2019phaselink}
Ross, Z.~E., Yue, Y., Meier, M.-A., Hauksson, E. \& Heaton, T.~H.
\newblock \href{https://doi.org/10.1029/2018jb016674}{PhaseLink: a deep learning approach to seismic phase association}.
\newblock \emph{J. Geophys. Res. Solid Earth} \textbf{124}, 856--869 (2019).

\bibitem{tan2021catalog}
Tan, Y.~J. \emph{et~al.}
\newblock \href{https://doi.org/10.1785/0320210001}{Machine-learning-based high-resolution earthquake catalog reveals how complex fault structures were activated during the 2016--2017 Central Italy sequence}.
\newblock \emph{Seism. Rec.} \textbf{1}, 11--19 (2021).

\bibitem{chiaraluce2022suites}
Chiaraluce, L. \emph{et~al.}
\newblock \href{https://doi.org/10.1038/s41597-022-01827-z}{A comprehensive suite of earthquake catalogues for the 2016--2017 Central Italy seismic sequence}.
\newblock \emph{Sci. Data} \textbf{9}, 710 (2022).

\bibitem{cheng2023focal}
Cheng, Y., Hauksson, E. \& Ben-Zion, Y.
\newblock \href{https://doi.org/10.1029/2022jb025975}{Refined earthquake focal mechanism catalog for Southern California derived with deep learning algorithms}.
\newblock \emph{J. Geophys. Res. Solid Earth} \textbf{128}, e2022JB025975 (2023).

\bibitem{chai2026quakemind}
Chai, C. \emph{et~al.}
\newblock QuakeMind: an MCP-based tool ecosystem for agent-orchestrated seismological workflows.
\newblock Preprint at \url{https://arxiv.org/abs/2612.03154} (2026).

\bibitem{liu2026trace}
Liu, F. \emph{et~al.}
\newblock TRACE: a multi-agent system for autonomous physical reasoning for seismology.
\newblock Preprint at \url{https://arxiv.org/abs/2603.21152v4} (2026).

\bibitem{tepp2025operational}
Tepp, G. \emph{et~al.}
\newblock \href{https://doi.org/10.1038/s41598-025-14491-1}{Improvements from incorporating machine learning algorithms into near real-time operational post-processing}.
\newblock \emph{Sci. Rep.} \textbf{15}, 28938 (2025).

\bibitem{chen2024texnet}
Chen, Y., Savvaidis, A., Siervo, D., Huang, D. \& Saad, O.~M.
\newblock \href{https://doi.org/10.1029/2024EA003890}{Near real-time earthquake monitoring in Texas using the highly precise deep learning phase picker}.
\newblock \emph{Earth Space Sci.} \textbf{11}, e2024EA003890 (2024).

\bibitem{yeck2021neic}
Yeck, W.~L. \emph{et~al.}
\newblock \href{https://doi.org/10.1785/0220200178}{Leveraging deep learning in global 24/7 real-time earthquake monitoring at the National Earthquake Information Center}.
\newblock \emph{Seismol. Res. Lett.} \textbf{92}, 469--480 (2021).

\bibitem{pugh2016bayes}
Pugh, D.~J., White, R.~S. \& Christie, P.~A.~F.
\newblock \href{https://doi.org/10.1093/gji/ggw146}{Automatic Bayesian polarity determination}.
\newblock \emph{Geophys. J. Int.} \textbf{206}, 275--291 (2016).

\bibitem{ross2018pwave}
Ross, Z.~E., Meier, M.-A. \& Hauksson, E.
\newblock \href{https://doi.org/10.1029/2017JB015251}{P wave arrival picking and first-motion polarity determination with deep learning}.
\newblock \emph{J. Geophys. Res. Solid Earth} \textbf{123}, 5120--5129 (2018).

\bibitem{zhao2023ditingmotion}
Zhao, M. \emph{et~al.}
\newblock \href{https://doi.org/10.3389/feart.2023.1103914}{DiTingMotion: a deep-learning first-motion-polarity classifier and its application to focal mechanism inversion}.
\newblock \emph{Front. Earth Sci.} \textbf{11}, 1103914 (2023).

\bibitem{mousavi2020location}
Mousavi, S.~M. \& Beroza, G.~C.
\newblock \href{https://doi.org/10.1109/tgrs.2020.2988770}{Bayesian-deep-learning estimation of earthquake location from single-station observations}.
\newblock \emph{IEEE Trans. Geosci. Remote Sens.} \textbf{58}, 8211--8224 (2020).

\bibitem{li2024seist}
Li, S. \emph{et~al.}
\newblock \href{https://doi.org/10.1109/TGRS.2024.3371503}{SeisT: a foundational deep-learning model for earthquake monitoring tasks}.
\newblock \emph{IEEE Trans. Geosci. Remote Sens.} \textbf{62}, 1--15 (2024).

\bibitem{lomax2019lomax}
Lomax, A., Michelini, A. \& Jozinović, D.
\newblock \href{https://doi.org/10.1785/0220180311}{An investigation of rapid earthquake characterization using single-station waveforms and a convolutional neural network}.
\newblock \emph{Seismol. Res. Lett.} \textbf{90}, 517--529 (2019).

\bibitem{lara2023early}
Lara, P., Bletery, Q., Ampuero, J.-P., Inza, A. \& Tavera, H.
\newblock \href{https://doi.org/10.1029/2023jb026575}{Earthquake early warning starting from 3 s of records on a single station with machine learning}.
\newblock \emph{J. Geophys. Res. Solid Earth} \textbf{128}, e2023JB026575 (2023).

\bibitem{zhang2023joint}
Zhang, J., Li, Z. \& Zhang, J.
\newblock \href{https://doi.org/10.1785/0220220247}{Simultaneous seismic phase picking and polarity determination with an attention-based neural network}.
\newblock \emph{Seismol. Res. Lett.} \textbf{94}, 813--828 (2023).

\bibitem{cai2026seismicxm}
Cai, Y. \emph{et~al.}
\newblock \href{https://doi.org/10.1785/0220250290}{SeismicXM: a cross-task foundation model for single-station seismic waveform processing}.
\newblock \emph{Seismol. Res. Lett.} \textbf{97}, 2550--2573 (2026).

\bibitem{huang2026mseptformer}
Huang, X. \& Zhang, Y.
\newblock \href{https://doi.org/10.1093/gji/ggaf453}{MSEP-TFormer: a multitask source estimation parameter transformer network for earthquake monitoring}.
\newblock \emph{Geophys. J. Int.} \textbf{244}, ggaf453 (2026).

\bibitem{liu2024seislm}
Liu, T. \emph{et~al.}
\newblock SeisLM: a foundation model for seismic waveforms.
\newblock Preprint at \url{https://arxiv.org/abs/2410.15765} (2024).

\bibitem{saad2026utrans}
Saad, O.~M., Chen, Y. \& Alkhalifah, T.
\newblock \href{https://doi.org/10.1038/s41598-026-41454-x}{U-Trans: a foundation model for seismic waveform representation and enhanced downstream earthquake tasks}.
\newblock \emph{Sci. Rep.} \textbf{16}, 12657 (2026).

\bibitem{wang2026seismollm}
Wang, X. \emph{et~al.}
\newblock \href{https://doi.org/10.1029/2025GL118505}{SeisMoLLM: advancing seismic monitoring via cross-modal transfer with pretrained large language model}.
\newblock \emph{Geophys. Res. Lett.} \textbf{53}, e2025GL118505 (2026).

\bibitem{blanco2026chattingearth}
Blanco, S.~E., Liu, J. \& Mousavi, S.~M.
\newblock Chatting with the Earth: seismic data processing via multimodal time-series language models.
\newblock Preprint at \url{https://arxiv.org/abs/2612.08456} (2026).

\bibitem{ross2018gpd}
Ross, Z.~E., Meier, M.-A., Hauksson, E. \& Heaton, T.~H.
\newblock \href{https://doi.org/10.1785/0120180080}{Generalized seismic phase detection with deep learning}.
\newblock \emph{Bull. Seismol. Soc. Am.} \textbf{108}, 2894--2901 (2018).

\bibitem{zhu2019phasenet}
Zhu, W. \& Beroza, G.~C.
\newblock \href{https://doi.org/10.1093/gji/ggy423}{PhaseNet: a deep-neural-network-based seismic arrival-time picking method}.
\newblock \emph{Geophys. J. Int.} \textbf{216}, 261--273 (2019).

\bibitem{soto2021dpp}
Soto, H. \& Schurr, B.
\newblock \href{https://doi.org/10.1093/gji/ggab266}{DeepPhasePick: a method for detecting and picking seismic phases from local earthquakes based on highly optimized convolutional and recurrent deep neural networks}.
\newblock \emph{Geophys. J. Int.} \textbf{227}, 1268--1294 (2021).

\bibitem{chai2025pickerxl}
Chai, C. \emph{et~al.}
\newblock \href{https://doi.org/10.1785/0220240353}{PickerXL, a large deep learning model to measure arrival times from noisy seismic signals}.
\newblock \emph{Seismol. Res. Lett.} \textbf{96}, 2394--2404 (2025).

\bibitem{chai2020transfer}
Chai, C. \emph{et~al.}
\newblock \href{https://doi.org/10.1029/2020gl088651}{Using a deep neural network and transfer learning to bridge scales for seismic phase picking}.
\newblock \emph{Geophys. Res. Lett.} \textbf{47}, e2020GL088651 (2020).

\bibitem{shi2024scale}
Shi, P. \emph{et~al.}
\newblock \href{https://doi.org/10.1029/2024jh000220}{From labquakes to megathrusts: scaling deep learning based pickers over 15 orders of magnitude}.
\newblock \emph{J. Geophys. Res. Mach. Learn. Comput.} \textbf{1}, e2024JH000220 (2024).

\bibitem{richter1935richter}
Richter, C.~F.
\newblock \href{https://doi.org/10.1785/bssa0250010001}{An instrumental earthquake magnitude scale}.
\newblock \emph{Bull. Seismol. Soc. Am.} \textbf{25}, 1--32 (1935).

\bibitem{dybing2024rapid}
Dybing, S.~N., Yeck, W.~L., Cole, H.~M. \& Melgar, D.
\newblock \href{https://doi.org/10.1785/0120230171}{Rapid estimation of single-station earthquake magnitudes with machine learning on a global scale}.
\newblock \emph{Bull. Seismol. Soc. Am.} \textbf{114}, 1523--1538 (2024).

\bibitem{mousavi2019stead}
Mousavi, S.~M., Sheng, Y., Zhu, W. \& Beroza, G.~C.
\newblock \href{https://doi.org/10.1109/ACCESS.2019.2947848}{STanford EArthquake Dataset (STEAD): a global data set of seismic signals for AI}.
\newblock \emph{IEEE Access} \textbf{7}, 179464--179476 (2019).

\bibitem{michelini2021instance}
Michelini, A. \emph{et~al.}
\newblock \href{https://doi.org/10.5194/essd-13-5509-2021}{INSTANCE -- the Italian seismic dataset for machine learning}.
\newblock \emph{Earth Syst. Sci. Data} \textbf{13}, 5509--5544 (2021).

\bibitem{ni2023pnw}
Ni, Y. \emph{et~al.}
\newblock \href{https://doi.org/10.26443/seismica.v2i1.368}{Curated Pacific Northwest AI-ready seismic dataset}.
\newblock \emph{Seismica} \textbf{2}(1) (2023).

\bibitem{zhu2025ceed}
Zhu, W. \emph{et~al.}
\newblock California earthquake dataset for machine learning and cloud computing.
\newblock Preprint at \url{https://arxiv.org/abs/2502.11500} (2025).

\bibitem{ncedc2014archive}
NCEDC.
\newblock Northern California Earthquake Data Center.
\newblock UC Berkeley Seismological Laboratory \url{https://doi.org/10.7932/NCEDC} (2014).

\bibitem{cole2023mlaapde}
Cole, H.~M., Yeck, W.~L. \& Benz, H.~M.
\newblock \href{https://doi.org/10.1785/0220230021}{MLAAPDE: a machine learning dataset for determining global earthquake source parameters}.
\newblock \emph{Seismol. Res. Lett.} \textbf{94}, 2489--2499 (2023).

\bibitem{munchmeyer2022whichpicker}
M{\"u}nchmeyer, J. \emph{et~al.}
\newblock \href{https://doi.org/10.1029/2021JB023499}{Which picker fits my data? A quantitative evaluation of deep learning based seismic pickers}.
\newblock \emph{J. Geophys. Res. Solid Earth} \textbf{127}, e2021JB023499 (2022).

\bibitem{woollam2022seisbench}
Woollam, J. \emph{et~al.}
\newblock \href{https://doi.org/10.1785/0220210324}{SeisBench---a toolbox for machine learning in seismology}.
\newblock \emph{Seismol. Res. Lett.} \textbf{93}, 1695--1709 (2022).

\bibitem{yu2023bench}
Yu, Z., Wang, W. \& Chen, Y.
\newblock \href{https://doi.org/10.1016/j.eqs.2022.10.001}{Benchmark on the accuracy and efficiency of several neural network based phase pickers using datasets from China Seismic Network}.
\newblock \emph{Earthq. Sci.} \textbf{36}, 113--131 (2023).

\bibitem{zhong2023clock}
Zhong, Z., Liu, Z., Tegmark, M. \& Andreas, J.
\newblock \href{https://proceedings.neurips.cc/paper_files/paper/2023/hash/56cbfbf49937a0873d451343ddc8c57d-Abstract-Conference.html}{The clock and the pizza: two stories in mechanistic explanation of neural networks}.
\newblock In \emph{Advances in Neural Information Processing Systems} \textbf{36}, 27223--27250 (2023).

\bibitem{huang2025degeneracy}
Huang, A., Singh, S.~H., Martinelli, F. \& Rajan, K.
\newblock \href{https://proceedings.neurips.cc/paper_files/paper/2025/hash/979d5a0ecc2cc3653928c5b793fc416b-Abstract-Conference.html}{Measuring and controlling solution degeneracy across task-trained recurrent neural networks}.
\newblock In \emph{Advances in Neural Information Processing Systems} \textbf{38}, 116632--116677 (2025).

\bibitem{liu2019pruning}
Liu, Z., Sun, M., Zhou, T., Huang, G. \& Darrell, T.
\newblock \href{https://openreview.net/forum?id=rJlnB3C5Ym}{Rethinking the value of network pruning}.
\newblock In \emph{Proc. International Conference on Learning Representations} (2019).

\bibitem{fang2025tinyfusion}
Fang, G., Li, K., Ma, X. \& Wang, X.
\newblock \href{https://doi.org/10.1109/CVPR52734.2025.01691}{TinyFusion: diffusion transformers learned shallow}.
\newblock In \emph{Proc. IEEE/CVF Conference on Computer Vision and Pattern Recognition} 18144--18154 (2025).

\bibitem{salim2026recovery}
Salim, L.~F. \emph{et~al.}
\newblock The fragility and dynamics of LLM pruning-recovery steps.
\newblock Preprint at \url{https://arxiv.org/abs/2610.15574} (2026).

\bibitem{wang2021selection}
Wang, R., Cheng, M., Chen, X., Tang, X. \& Hsieh, C.-J.
\newblock \href{https://openreview.net/forum?id=PKubaeJkw3}{Rethinking architecture selection in differentiable NAS}.
\newblock In \emph{Proc. International Conference on Learning Representations} (2021).

\bibitem{yu2020search}
Yu, K., Sciuto, C., Jaggi, M., Musat, C. \& Salzmann, M.
\newblock \href{https://openreview.net/pdf?id=H1loF2NFwr}{Evaluating the search phase of neural architecture search}.
\newblock In \emph{Proc. International Conference on Learning Representations} (2020).

\bibitem{xu2022interference}
Xu, J. \emph{et~al.}
\newblock \href{https://proceedings.mlr.press/v162/xu22h.html}{Analyzing and mitigating interference in neural architecture search}.
\newblock In \emph{Proc. 39th International Conference on Machine Learning} PMLR \textbf{162}, 24646--24662 (2022).

\bibitem{evans2013dualprocess}
Evans, J.~St.~B.~T. \& Stanovich, K.~E.
\newblock \href{https://doi.org/10.1177/1745691612460685}{Dual-process theories of higher cognition: advancing the debate}.
\newblock \emph{Perspect. Psychol. Sci.} \textbf{8}, 223--241 (2013).

\bibitem{almeida2026systemone}
Almeida, D.
\newblock Introducing System One models \& Jev.
\newblock \emph{TypeSafe AI Blog} \url{https://typesafe.ai/blog/introducing-system-one-models-and-jev} (15 September 2026).

\bibitem{zhang2026clinicalsystemone}
Zhang, A. \emph{et~al.}
\newblock A general-purpose System One decision model for clinical records.
\newblock Preprint at \url{https://arxiv.org/abs/2610.27099} (2026).

\bibitem{naoi2026phasenext}
Naoi, M., Shimojo, K. \& Tamaribuchi, K.
\newblock \href{https://doi.org/10.1186/s40623-026-02578-6}{PhaseNeXt: neural phase picker trained on 20-year records to process the JMA-unified data set}.
\newblock \emph{Earth Planets Space} \textbf{78}, 245 (2026).

\bibitem{saad2023eqcct}
Saad, O.~M. \emph{et~al.}
\newblock \href{https://doi.org/10.1109/TGRS.2023.3319440}{EQCCT: a production-ready earthquake detection and phase-picking method using the compact convolutional transformer}.
\newblock \emph{IEEE Trans. Geosci. Remote Sens.} \textbf{61}, 1--15 (2023).

\bibitem{aguilarsuarez2025skynet}
Aguilar Suarez, A.~L. \& Beroza, G.
\newblock \href{https://doi.org/10.26443/seismica.v4i1.1431}{Picking regional seismic phase arrival times with deep learning}.
\newblock \emph{Seismica} \textbf{4}(1) (2025).

\bibitem{peng2025eqtp}
Peng, L., Li, L. \& Zeng, X.
\newblock \href{https://doi.org/10.3390/app15073424}{A microseismic phase picking and polarity determination model based on the Earthquake Transformer}.
\newblock \emph{Appl. Sci.} \textbf{15}, 3424 (2025).

\bibitem{michel2019heads}
Michel, P., Levy, O. \& Neubig, G.
\newblock \href{https://proceedings.neurips.cc/paper_files/paper/2019/hash/2c601ad9d2ff9bc8b282670cdd54f69f-Abstract.html}{Are sixteen heads really better than one?}
\newblock In \emph{Advances in Neural Information Processing Systems} \textbf{32}, 14014--14024 (2019).

\bibitem{men2025shortgpt}
Men, X. \emph{et~al.}
\newblock \href{https://aclanthology.org/2025.findings-acl.1035/}{ShortGPT: layers in large language models are more redundant than you expect}.
\newblock In \emph{Findings of the Association for Computational Linguistics: {ACL} 2025} 20192--20204 (2025).

\bibitem{prasanna2020tickets}
Prasanna, S., Rogers, A. \& Rumshisky, A.
\newblock \href{https://aclanthology.org/2020.emnlp-main.259/}{When BERT plays the lottery, all tickets are winning}.
\newblock In \emph{Proc. 2020 Conference on Empirical Methods in Natural Language Processing} 3208--3229 (2020).

\bibitem{sajjad2023dropping}
Sajjad, H., Dalvi, F., Durrani, N. \& Nakov, P.
\newblock \href{https://doi.org/10.1016/j.csl.2022.101429}{On the effect of dropping layers of pre-trained transformer models}.
\newblock \emph{Comput. Speech Lang.} \textbf{77}, 101429 (2023).

\bibitem{gromov2025deeper}
Gromov, A., Tirumala, K., Shapourian, H., Glorioso, P. \& Roberts, D.~A.
\newblock \href{https://proceedings.iclr.cc/paper_files/paper/2025/hash/cbabc2f70de2dd09f491a8715ec3e80f-Abstract-Conference.html}{The unreasonable ineffectiveness of the deeper layers}.
\newblock In \emph{Proc. International Conference on Learning Representations} 81906--81920 (2025).

\bibitem{tigges2024circuits}
Tigges, C., Hanna, M., Yu, Q. \& Biderman, S.
\newblock \href{https://proceedings.neurips.cc/paper_files/paper/2024/hash/47c7edadfee365b394b2a3bd416048da-Abstract-Conference.html}{LLM circuit analyses are consistent across training and scale}.
\newblock In \emph{Advances in Neural Information Processing Systems} \textbf{37}, 40699--40731 (2024).

\bibitem{pandere2026rewired}
Pandere, S.~S. \emph{et~al.}
\newblock \href{https://aclanthology.org/2026.blackboxnlp-1.28/}{Rewired or gated? How instruction tuning shapes knowledge-conflict circuits in LLMs}.
\newblock In \emph{Proc. 9th BlackboxNLP Workshop: Analyzing and Interpreting Neural Networks for NLP} 465--476 (2026).

\bibitem{merullo2024reuse}
Merullo, J., Eickhoff, C. \& Pavlick, E.
\newblock \href{https://proceedings.iclr.cc/paper_files/paper/2024/hash/4ffbfbcf4ad7304d57158b046525e46c-Abstract-Conference.html}{Circuit component reuse across tasks in transformer language models}.
\newblock In \emph{Proc. International Conference on Learning Representations} 18349--18377 (2024).

\bibitem{mcgrath2023hydra}
McGrath, T., Rahtz, M., Kram{\'a}r, J., Mikulik, V. \& Legg, S.
\newblock The Hydra effect: emergent self-repair in language model computations.
\newblock Preprint at \url{https://arxiv.org/abs/2307.15771} (2023).

\bibitem{rushing2024selfrepair}
Rushing, C. \& Nanda, N.
\newblock \href{https://proceedings.mlr.press/v235/rushing24a.html}{Explorations of self-repair in language models}.
\newblock In \emph{Proc. 41st International Conference on Machine Learning} PMLR \textbf{235}, 42836--42855 (2024).

\bibitem{yosinski2014transfer}
Yosinski, J., Clune, J., Bengio, Y. \& Lipson, H.
\newblock \href{https://proceedings.neurips.cc/paper_files/paper/2014/hash/532a2f85b6977104bc93f8580abbb330-Abstract.html}{How transferable are features in deep neural networks?}
\newblock In \emph{Advances in Neural Information Processing Systems} \textbf{27}, 3320--3328 (2014).

\bibitem{bansal2021stitching}
Bansal, Y., Nakkiran, P. \& Barak, B.
\newblock \href{https://proceedings.neurips.cc/paper_files/paper/2021/hash/01ded4259d101feb739b06c399e9cd9c-Abstract.html}{Revisiting model stitching to compare neural representations}.
\newblock In \emph{Advances in Neural Information Processing Systems} \textbf{34}, 225--236 (2021).

\bibitem{caruana1997multitask}
Caruana, R.
\newblock \href{https://doi.org/10.1023/A:1007379606734}{Multitask learning}.
\newblock \emph{Mach. Learn.} \textbf{28}, 41--75 (1997).

\bibitem{zamir2018taskonomy}
Zamir, A.~R. \emph{et~al.}
\newblock \href{https://doi.org/10.1109/CVPR.2018.00391}{Taskonomy: disentangling task transfer learning}.
\newblock In \emph{Proc. IEEE/CVF Conference on Computer Vision and Pattern Recognition} 3712--3722 (2018).

\bibitem{lyle2023plasticity}
Lyle, C. \emph{et~al.}
\newblock \href{https://proceedings.mlr.press/v202/lyle23b.html}{Understanding plasticity in neural networks}.
\newblock In \emph{Proc. 40th International Conference on Machine Learning} PMLR \textbf{202}, 23190--23211 (2023).

\bibitem{dohare2024plasticity}
Dohare, S. \emph{et~al.}
\newblock \href{https://doi.org/10.1038/s41586-024-07711-7}{Loss of plasticity in deep continual learning}.
\newblock \emph{Nature} \textbf{632}, 768--774 (2024).

\bibitem{wang2026conditional}
Wang, X. \& Mousavi, S.~M.
\newblock Conditional benefits of pretraining for seismic monitoring: a systematic evaluation.
\newblock Preprint at \url{https://arxiv.org/abs/2612.20419} (2026).

\bibitem{bran2024chemcrow}
M.~Bran, A. \emph{et~al.}
\newblock \href{https://doi.org/10.1038/s42256-024-00832-8}{Augmenting large language models with chemistry tools}.
\newblock \emph{Nat. Mach. Intell.} \textbf{6}, 525--535 (2024).

\bibitem{nied2019kiknet}
{National Research Institute for Earth Science and Disaster Resilience}.
\newblock NIED K-NET, KiK-net.
\newblock National Research Institute for Earth Science and Disaster Resilience \url{https://doi.org/10.17598/NIED.0004} (2019).

\bibitem{yang2025qwen3}
Yang, A. \emph{et~al.}
\newblock Qwen3 technical report.
\newblock Preprint at \url{https://arxiv.org/abs/2505.09388} (2025).

\bibitem{hu2022lora}
Hu, E.~J. \emph{et~al.}
\newblock \href{https://openreview.net/forum?id=nZeVKeeFYf9}{LoRA: low-rank adaptation of large language models}.
\newblock In \emph{Proc. International Conference on Learning Representations} (2022).

\bibitem{zhang2024patching}
Zhang, F. \& Nanda, N.
\newblock \href{https://proceedings.iclr.cc/paper_files/paper/2024/hash/06a52a54c8ee03cd86771136bc91eb1f-Abstract-Conference.html}{Towards best practices of activation patching in language models: metrics and methods}.
\newblock In \emph{Proc. International Conference on Learning Representations} 1651--1678 (2024).

\bibitem{goldowskydill2023path}
Goldowsky-Dill, N., MacLeod, C., Sato, L. \& Arora, A.
\newblock Localizing model behavior with path patching.
\newblock Preprint at \url{https://arxiv.org/abs/2304.05969} (2023).

\bibitem{geiger2024alignments}
Geiger, A., Wu, Z., Potts, C., Icard, T. \& Goodman, N.
\newblock \href{https://proceedings.mlr.press/v236/geiger24a.html}{Finding alignments between interpretable causal variables and distributed neural representations}.
\newblock In \emph{Proc. 3rd Conference on Causal Learning and Reasoning} PMLR \textbf{236}, 160--187 (2024).

\bibitem{makelov2024illusion}
Makelov, A., Lange, G., Geiger, A. \& Nanda, N.
\newblock \href{https://proceedings.iclr.cc/paper_files/paper/2024/hash/70b8505ac79e3e131756f793cd80eb8d-Abstract-Conference.html}{Is this the subspace you are looking for? An interpretability illusion for subspace activation patching}.
\newblock In \emph{Proc. International Conference on Learning Representations} 26486--26515 (2024).

\bibitem{cole2022mlaapdedata}
Cole, H.~M. \& Yeck, W.~L.
\newblock Global Earthquake Machine Learning Dataset: Machine Learning Asset Aggregation of the {PDE (MLAAPDE)}.
\newblock U.S. Geological Survey \url{https://doi.org/10.5066/P96FABIB} (2022).

\bibitem{michelini2021instancedata}
Michelini, A. \emph{et~al.}
\newblock {INSTANCE} The {Italian} Seismic Dataset For Machine Learning.
\newblock Istituto Nazionale di Geofisica e Vulcanologia \url{https://doi.org/10.13127/instance} (2021).

\bibitem{cencnedcmajorwaveforms}
China Earthquake Networks Center, National Earthquake Data Center.
\newblock Waveform Data for Major Global Earthquakes Since January 1, 2025.
\newblock \url{https://data.earthquake.cn/datashare/report.shtml?PAGEID=bigearthqauke_event} (accessed 8 December 2026).

\bibitem{cvo2001cc}
Cascades Volcano Observatory/USGS.
\newblock Cascade Chain Volcano Monitoring.
\newblock International Federation of Digital Seismograph Networks \url{https://doi.org/10.7914/SN/CC} (2001).

\bibitem{usgs2017comcat}
{U.S. Geological Survey}.
\newblock Advanced National Seismic System ({ANSS}) Comprehensive Catalog.
\newblock U.S. Geological Survey \url{https://doi.org/10.5066/F7MS3QZH} (2017).

\bibitem{tozer2019srtm15}
Tozer, B. \emph{et~al.}
\newblock \href{https://doi.org/10.1029/2019EA000658}{Global bathymetry and topography at 15 arc sec: SRTM15+}.
\newblock \emph{Earth Space Sci.} \textbf{6}, 1847--1864 (2019).

\end{thebibliography}
\end{document}